# Learning transferable aerodynamic laws across heterogeneous flapping-wing platforms: from simulation to a dynamically scaled robotic wing

**Haichuan Li**
haichuan.li@evenrobot.com
**https://haichuan.evenrobot.com/blog/domaintransfer/**

**Abstract**

Model-based control, estimation and design of flapping-wing robots require instantaneous aerodynamic force models, yet identifying one on a new platform demands intrusive force measurement in a controlled fluid, so experimental data are scarce where simulation is abundant. We study how to transfer a force model from simulation to a physical platform that shares the governing physics but differs in geometry, fluid medium, flapping frequency ($\sim 100\times$) and observable state. We first show, without any learned model, that a simulated wing in air and a dynamically scaled robotic wing in mineral oil obey a common non-dimensional normal-force law (shape $R^2 = 0.95$ after absorbing one scalar). We then propose a predictor that represents kinematics in stroke phase and factorises into a domain-private input map, a shared law operator and a domain-private two-parameter output scale. Calibrating only the two scalars gives $R^2 = 0.76$ on the target; fine-tuning on $128$ target trajectories gives $0.96$, against $0.87$ for target-only training, on every seed and budget. On a second platform, a water-tank wing with fixed kinematics, fine-tuning gains up to $0.13$ over target-only training. We prove that feature-distribution alignment, the dominant adaptation paradigm, conflicts with law sharing whenever the domains induce different response distributions, and derive a Wasserstein lower bound on the resulting law distortion. Across $105$ models of an alignment sweep, distortion stays above the floor the bound predicts, and the bound separates penalties that reduce the Wasserstein distance between representations from those that do not. Folding the angle of attack to its magnitude, by contrast, defeats every transfer method tested.

## Introduction

Flapping-wing robots now span insect-scale vehicles (Ma et al. 2013; Jafferis et al. 2019), hummingbird-scale platforms (Fei et al. 2019) and tailless robotic flappers agile enough to reproduce the banked turns of flies (Karásek et al. 2018). Each relies on a model that maps wing kinematics to instantaneous aerodynamic force: to size the wing and actuators, to simulate flight before it is attempted, and to design or adapt the controller (Whitney and Wood 2010; Chirarattananon et al. 2014). Flapping aerodynamics are governed by unsteady, three-dimensional vortex flows that resist closed-form description (Sane 2003; Wang 2005; Shyy et al. 2010), so these models are either quasi-steady approximations calibrated on the platform at hand (Sane and Dickinson 2002; Nakata et al. 2015) or learned from measurements (Bayiz and Cheng 2021b).

Either route is expensive on a new platform. Force measurement on a physical flapping wing requires a multi-axis load cell, a controlled fluid environment, and post-processing to remove inertial, buoyancy and gravitational components (Bayiz and Cheng 2021b);

worse, the sensor, its wiring and its mounting perturb the wing dynamics being measured. The state-space model of Bayiz and Cheng (2021b), for instance, was trained and tested on $548$ measured trajectories. Simulation, by contrast, is nearly free and non-intrusive. This asymmetry motivates sim-to-real transfer of the force model itself: learn the aerodynamic law from abundant simulation, and use a small experimental budget to identify what is specific to the target platform.

Sim-to-real transfer in robotics usually means transferring a policy, made robust by randomising the simulator (Tobin et al. 2017; Peng et al. 2018), or learning a residual on top of a nominal model from real data (Shi et al. 2019; Bauersfeld et al. 2021; O’Connell et al. 2022). Both treat the real system as a perturbation of the simulated one. Flapping-wing platforms are instead related by *dimensional scaling*. In the pair we study—a simulated rigid flat-plate wing in air and the dynamically scaled robotic wing of Bayiz and Cheng (2021b) in mineral oil (Figure 1a, b)—both platforms operate in the leading-edge-vortex regime ($\mathrm{Re} \sim 10^3$–$10^4$) at comparable reduced frequency, but flapping frequency and pitching rate differ by about two orders of magnitude, fluid density by $650\times$, and the force scale by a factor the learner never observes. A predictor trained on one domain and applied to the other reads inputs whose numerical scale is entirely unfamiliar, even though the underlying relation is unchanged.

Our approach separates what transfers from what does not. We represent kinematics in stroke phase rather than absolute time, which removes the frequency gap by construction, and factorise the predictor into a domain-private input map, a shared law operator, and a domain-private output scale (Figure 2b). What is shared is the normal-force law; what stays private is its scale (Figure 1d). We do *not* align the two domains’ feature distributions, and we show why: alignment and law sharing are incompatible whenever the domains operate at different points of the law, and the conflict can be quantified.

Our contributions are:

1. **A model-independent test that transfer is physically possible** (Section ). Before any learning, the two domains’ normal-force coefficients coincide once a single scalar factor is absorbed (Pearson $\rho = 0.98$, shape $R^2 = 0.95$). This turns “does it transfer?” from a question about the learner into a question about the method.
2. **A predictor that transfers the law and not the units** (Section ). Calibrating two output scalars on the target gives $R^2 = 0.761$; fine-tuning on $128$ target trajectories gives $R^2 = 0.958$ against $0.865$ for target-only training, and transfer wins on every seed at every budget from $4$ to $128$ trajectories. On a second physical platform, a water-tank wing with a fixed stroke schedule and wake–wing interaction, two-scalar calibration fails but fine-tuning still gains $0.09$–$0.13$ over target-only training on every seed (Section ).
3. **A quantitative account of why distribution alignment fails here** (Sections – ). We prove that alignment and law sharing are incompatible when the domains induce different response distributions, and bound the law distortion from below by the Wasserstein distance between those distributions minus a Lipschitz multiple of the residual representation distance. Across all $105$ models of an alignment sweep, distortion stays above the floor the bound predicts, and the bound separates the penalties it constrains from those it does not (Section ). Over a four-decade sweep, no published alignment method improves on a source-only model by more than $0.001$ in $R^2$.

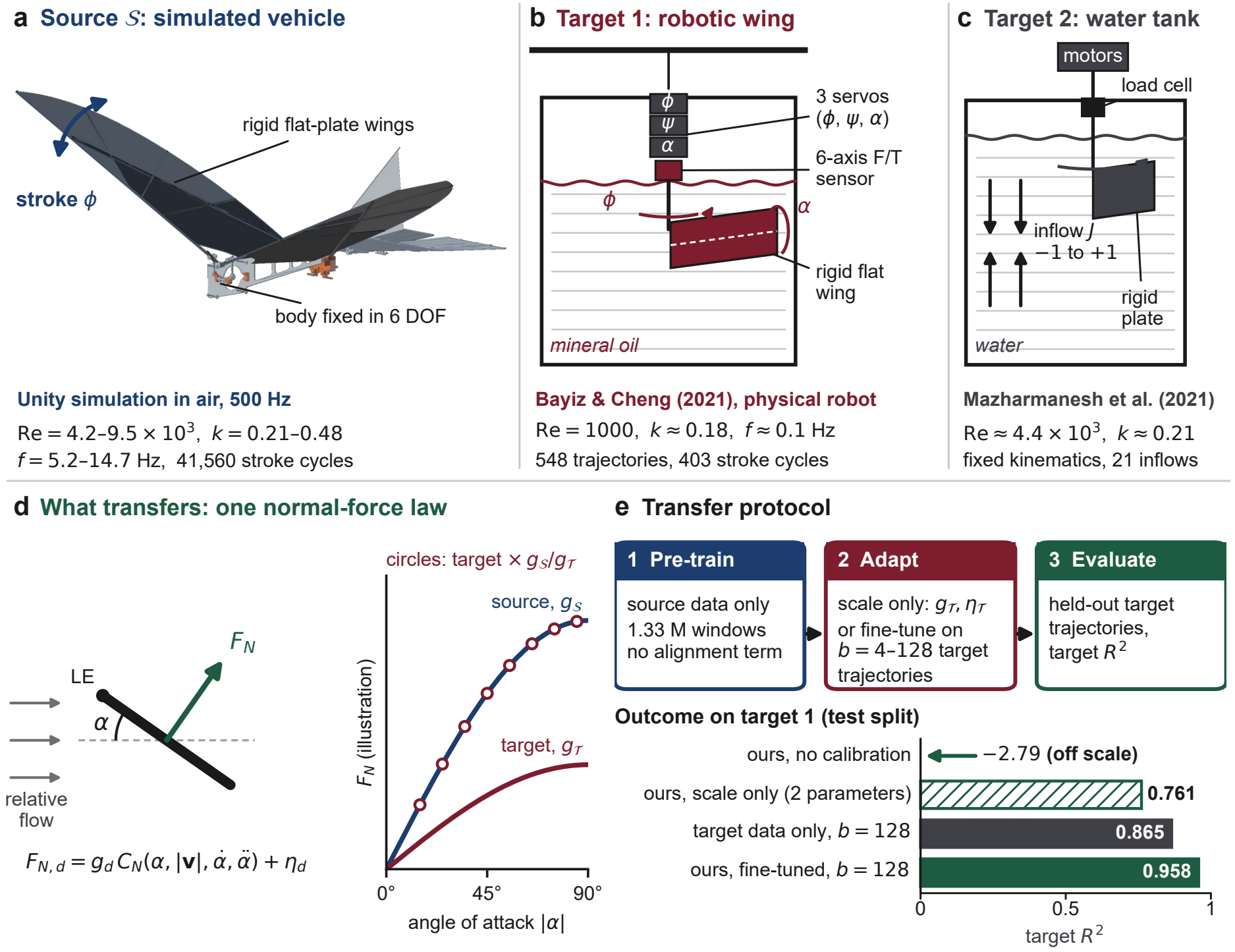

**Figure 1. Platforms, transferable quantity and protocol.** (a) Source: the simulated flapping-wing vehicle (rendering of our model). The body is fixed in all six degrees of freedom, so the recorded force is purely aerodynamic. (b) First target: the dynamically scaled robotic wing of Bayiz and Cheng (2021b), immersed in mineral oil and driven by three servos (stroke $\phi$, deviation $\psi$, pitch $\alpha$), with a six-axis force/torque sensor at the wing root. (c) Second target: the rigid flat-plate wing of Mazharmanesh et al. (2021) in a water tank, run on a single fixed stroke schedule under $21$ settings of uniform vertical inflow (Section ). Panels (b) and (c) are schematics drawn for this paper from the descriptions in the cited works. (d) What transfers: the normal force $F_N$ acts perpendicular to the plate, which meets the relative flow at angle of attack $\alpha$. Both platforms follow the same law $C_N$ with a private scale $g_d$ and offset $\eta_d$; the curves are an illustration, and the measured comparison is in Figure 3. (e) Protocol and headline results on the first target (Section ). Pre-training uses source data only and no alignment term; adaptation fits either the two output scalars or the full model on $b$ target trajectories.

4. **Practical findings for building force models of flapping-wing robots** (Sections – and Appendix ). The normal-force coefficient is odd in the angle of attack, so folding $\alpha$ to $|\alpha|$ removes the sign of the force from the input and drives every method tested below $R^2 = 0$. The released channel ordering of the public target dataset differs from its published specification. And, with Reynolds number and training-set size controlled, transfer shows no detectable sensitivity to the reduced frequency between $1.5$ and $2.8$ times the target value.

5. **A model light enough for onboard use** (Section ): $12{,}195$ parameters, about $1.2 \times 10^4$ multiply–accumulate operations per prediction, and $16$–$20\times$ faster training than the subspace-alignment baselines.

The remainder of the paper is organised as follows. Section reviews related work. Section states the force model and derives the requirements a transferable predictor must meet. Section presents the predictor and the theoretical results. Sections and describe the experimental setup and results, and Section discusses implications, practical guidance and limitations. Appendices give the simulator configuration, data assembly, hyperparameters, numerical details and complete per-seed results.

## Related work

*Aerodynamic models for flapping-wing robots.* Flapping loads arise from coupled translational, rotational, added-mass and wake-history effects, producing phase-dependent responses that steady or memoryless formulations represent poorly (Dickinson et al. 1999; Sane and Dickinson 2002; Sane 2003; Wang 2005). Quasi-steady blade-element models calibrated on revolving or flapping wings (Sane and Dickinson 2002; Whitney and Wood 2010) or against computational fluid dynamics (Nakata et al. 2015) predict instantaneous forces well on the platform they were fitted to, and underpin the design, simulation and control of flapping-wing robots (Whitney and Wood 2010; Chirarattananon et al. 2014; Fei et al. 2019). Data-driven models extend them: Bayiz and Cheng (2021b) trained a probabilistic recurrent state-space model (Doerr et al. 2018) on a dynamically scaled robotic wing, and Sharvit et al. (2025) learned the inverse map from desired force to wing motion, evaluating on the same public dataset. All of these are identified within a single platform and flow regime. We ask how much of such a model can be carried to a platform it was not fitted on.

*Sim-to-real transfer and learned dynamics in aerial robotics.* Simulation-to-reality transfer of control policies is commonly achieved by randomising visual or dynamical simulator parameters during training (Tobin et al. 2017; Peng et al. 2018); Fei et al. (2019) transfer hovering and manoeuvring policies to a hummingbird-scale robot in this way. Learned dynamics models for aerial vehicles typically augment a nominal physics model with a residual fitted on real flight data: a spectrally normalised residual for near-ground effects (Shi et al. 2019), a blade-element model with a learned correction (Bauersfeld et al. 2021), or a domain-adversarially meta-learned basis adapted online by least squares (O’Connell et al. 2022). Residual physics has been used in the same spirit for manipulation (Zeng et al. 2020). These methods assume that the real system is a perturbation of the simulated one, observed through the same state variables. In our setting the platforms are related by dimensional scaling, their kinematic distributions barely overlap, and the scale between their forces has to be estimated from target data.

*Domain adaptation for regression, and its limits.* Most unsupervised domain-adaptation methods align feature distributions by moment matching (Sun and Saenko 2016), kernel mean embeddings (Long et al. 2015), or adversarial training (Ganin et al. 2016), motivated by bounds in which target error is controlled by source error plus a divergence between the domains (Ben-David et al. 2010). Two methods target regression directly: RSD aligns principal angles between feature subspaces, motivated by the observation that regression—unlike classification—is sensitive to feature scaling (Chen et al. 2021); DARE-GRAM aligns the inverse Gram matrices that determine the least-squares solution (Nejjar et al. 2023). Both retain the premise that source and target representations should coincide. That premise is known to fail in classification when the label distributions differ: Zhao et al. (2019) lower-bound the joint error of any invariant representation by the Jensen–Shannon distance between the label marginals, and Johansson et al. (2019) and Wu et al. (2019) give further conditions under which invariance is harmful. Our Theorems 1 and 2 are the regression counterpart in the 2-Wasserstein metric, with an explicit Lipschitz trade-off for partial alignment, and we use them as falsifiable predictions on trained models rather than as worst-case statements.

*Transfer by fine-tuning.* Full fine-tuning can distort pretrained features under distribution shift, motivating linear probing first (Kumar et al. 2022), adapting only the layers matched to the shift (Lee et al. 2023), interpolating pretrained and fine-tuned weights (Wortsman et al. 2022), restricting updates to biases (Ben Zaken et al. 2022), low-rank updates (Hu et al. 2022), inserted adapters (Houlsby et al. 2019), regularising towards the pretrained solution (Li et al. 2018), or mixing samples with similar labels (Yao et al. 2022). We evaluate all of these on our architecture, so that the comparison isolates the adaptation strategy.

*Physics-informed learning across domains.* Physics-informed learning embeds known structure into the model or loss (Karniadakis et al. 2021), and sparse regression can recover governing equations from data (Brunton et al. 2016); operator learning has been transferred between simulated domains under conditional shift (Goswami et al. 2022). Our use of physics is narrower: dimensional analysis (Buckingham 1914) tells us which factors of the force are platform-specific and which are shared, and the architecture mirrors that split. We pretrain on simulation and adapt to a physical platform, with the aerodynamic law itself as the transferred object.

## Physical background

This section states the force model, identifies which of its factors are platform-dependent, and derives three requirements that the predictor of Section must satisfy. Configuration values and calibration procedures are in Appendix .

## *Quasi-steady force*

For a rigid flat-plate wing section at angle of attack $\alpha$ relative to an incident flow of magnitude $|v|$, the quasi-steady force normal to the wing surface is

$$\begin{aligned} F_{\mathrm{qs}} &= \tfrac{1}{2}\, \rho\, S\, |v|^2\, C_N(\alpha), \\ C_N(\alpha) &= C_L(\alpha) \cos\alpha + C_D(\alpha) \sin\alpha, \end{aligned} \tag{1}$$

with $\rho$ the fluid density and $S$ the wing area. For the coefficients we adopt the leading-edge suction analogy (Polhamus 1969), which Dickinson et al. (1999) showed fits revolving-wing measurements at $\mathrm{Re} \sim 10^2$–$10^3$:

$$\begin{aligned} C_L(\alpha) &= A_1 \sin 2\alpha, \\ C_D(\alpha) &= C_{D0} + A_2\, (1 - \cos 2\alpha). \end{aligned} \tag{2}$$

Substituting (2) into (1),

$$\begin{aligned} C_N(\alpha) = {}& A_1 \sin 2\alpha \cos\alpha \\ & + \left[ C_{D0} + A_2 (1 - \cos 2\alpha) \right] \sin\alpha, \end{aligned} \tag{3}$$

whose derivative is $C_N'(\alpha) = \cos\alpha \left[ 2A_1 + C_{D0} + 6(A_2 - A_1) \sin^2\alpha \right]$. $C_N$ is therefore monotone increasing on $[0, \pi/2]$ whenever $6A_2 + C_{D0} > 4A_1$, which holds for the values used here ($A_1 = A_2$; Table 5), with limits

$$\begin{aligned} C_N(\alpha) &\simeq (2A_1 + C_{D0})\, \alpha \quad (\alpha \to 0), \\ C_N(\pi/2) &= C_{D0} + 2A_2. \end{aligned} \tag{4}$$

Since $C_L(-\alpha) = -C_L(\alpha)$ and $C_D(-\alpha) = C_D(\alpha)$ by (2), both terms of (3) are odd, so $C_N(-\alpha) = -C_N(\alpha)$. Section relies on this.

Monotonicity is not incidental. A thin-airfoil model capping $C_L$ at a stall value $C_{L,\max}$ gives $C_N = C_{L,\max} \cos\alpha + C_D \sin\alpha$, which *decreases* once the cap binds. Appendix documents a source configuration in which this occurred and the resulting failure to transfer, and Appendix validates (2) against an independent rigid-wing dataset.

## *Added mass*

The acceleration reaction of the fluid contributes a force independent of the circulatory state. For a two-dimensional flat plate of chord $c$ and span $b$ (Sane and Dickinson 2002),

$$\begin{aligned} F_{\mathrm{am}} = {}& \rho\, \frac{\pi}{4}\, c^2 b \left[ \dot{v} \sin\alpha + v\, \dot{\alpha} \cos\alpha \right] \\ & - \rho\, \frac{\pi}{16}\, c^3 b\, \ddot{\alpha}, \end{aligned} \tag{5}$$

where the first line is the translational and the second the rotational contribution. The total force is $F = F_{\mathrm{qs}} + \lambda F_{\mathrm{am}}$, with $\lambda$ a calibration constant (Appendix ). Unlike $F_{\mathrm{qs}}$, (5) depends on time derivatives and hence on the recent history of the state.

## *Platform dependence and shared aerodynamic structure*

Combining the quasi-steady and added-mass contributions, and making the platform dependence explicit through the subscript $d$,

$$
\begin{aligned}
F_d(u) = {} & \tfrac{1}{2}\rho_d S_d\,|v|^2 C_N(\alpha) \\
& + \rho_d c_d^2 b_d \lambda_d \Big[ \tfrac{\pi}{4}\big(\dot{v}\sin\alpha + v\dot{\alpha}\cos\alpha\big) \\
& \qquad\qquad - \tfrac{\pi}{16} c_d\,\ddot{\alpha} \Big].
\end{aligned}
\tag{6}
$$

Fluid density, wing geometry and the added-mass calibration determine the force scale of each platform, whereas the state dependence is governed by the same variables throughout: $\alpha$, $|v|$, $\dot{v}$, $\dot{\alpha}$ and $\ddot{\alpha}$. Two qualifications are needed before this can be turned into a transfer hypothesis.

First, the two contributions carry different scales, $\frac{1}{2}\rho_d S_d$ and $\rho_d c_d^2 b_d \lambda_d$. These collapse to a single platform constant only if $S_d \propto c_d b_d$ and the ratio of added-mass to quasi-steady contributions is fixed across platforms. The second condition is not satisfied here, since $\lambda_d$ is calibrated per platform (Appendix ). Second, the rotational added-mass term retains an explicit chord dependence through $c_d$, so even the bracketed expression is not strictly platform-free.

Equation (6) therefore does not imply an exact single-scalar separation. What it does motivate is a weaker and empirically testable hypothesis: that the dominant nonlinear response can be shared once each platform's inputs and outputs are separately calibrated. Section tests this hypothesis directly, before any learning.

The two platforms also occupy markedly different regions of the kinematic space. A transferable predictor must consequently meet three requirements:

**R1 (private input map).** A domain-private input map must accommodate the differing numerical ranges without forcing the source and target distributions to coincide.

**R2 (shared law).** A shared nonlinear operator must represent the common dependence of force on the calibrated kinematic variables; this operator is the component transferred between domains.

**R3 (private output scale).** A domain-private affine output map must absorb the remaining platform-specific amplitude and offset.

Section implements this factorisation directly.

The same distinction indicates why indiscriminate distribution alignment can be counterproductive. The domain shift here is not a nuisance transformation of otherwise equivalent measurements; the two systems evaluate the aerodynamic response over different regions of its physical argument space. Forcing their latent distributions to coincide can therefore remove information required to preserve the response law. Sections and formalise and quantify this conflict.

## *Dimensionless groups*

Two groups govern the regime: the Reynolds number $\mathrm{Re} = Uc/\nu$, which sets the viscous scale, and the reduced frequency $k = \pi f c/U$, which sets the degree of unsteadiness. Both require a reference velocity; we use the average wing-tip speed throughout, following Bayiz and Cheng (2021b). For our two platforms,

$$\frac{\mathrm{Re}_{\mathcal{S}}}{\mathrm{Re}_{\mathcal{T}}} \approx 7, \qquad \frac{k_{\mathcal{S}}}{k_{\mathcal{T}}} \approx 1.7, \tag{7}$$

with values tabulated in Appendix .

Both platforms sit within $\mathrm{Re} \sim 10^3$–$10^4$, where flapping-wing forces are governed by a stable leading-edge vortex and depend only weakly on $\mathrm{Re}$ (Sane and Dickinson 2002; Nakata et al. 2015). The reduced frequencies stay within a factor of two for a structural reason: since $U \propto f$ for a periodic stroke, $k$ reduces to $\pi/(4\Phi\,(r_{\mathrm{tip}}/c))$, independent of frequency (Appendix ). A difference of about two orders of magnitude in physical flapping rate therefore leaves $k$ almost unchanged, and what remains is set by stroke amplitude and aspect ratio: $32^\circ$–$72^\circ$ and $2.9$ on the source, $40^\circ$–$90^\circ$ and $3.9$ on the target. The resulting ranges of $k$ overlap. The second target platform introduced in Section , a water tank, sits at $\mathrm{Re} \approx 4.4 \times 10^3$ and $k \approx 0.21$ on the same definition.

The transfer problem is consequently not one of mismatched flow regimes. It is that the source is a quasi-steady model with an added-mass correction, while the target is a physical flow containing leading-edge vortices, wake capture and rotational circulation—effects the simulator does not represent at all.

# Method

## *Problem formalisation*

Let $\mathcal{U} \subset \mathbb{R}^5$ denote the instantaneous kinematic space appearing in (6),

$$u = \bigl(\alpha,\ |v|,\ \dot{v},\ \dot{\alpha},\ \ddot{\alpha}\bigr). \tag{8}$$

A domain $d$ is characterised by a kinematic distribution $P_d$ and a force response $F_d : \mathcal{U} \to \mathbb{R}$. Motivated by (6) we model the response as

$$F_d(u) = g_d\, C\bigl(T_d(u)\bigr) + \eta_d + \varepsilon_d(u), \tag{9}$$

where $T_d$ is a domain-private input transformation, $C$ a shared nonlinear response, $(g_d, \eta_d)$ domain-private output-calibration parameters, and $\varepsilon_d$ collects platform-specific effects the factorisation does not represent—including the residual chord dependence of the rotational added-mass term identified in Section . The central transfer hypothesis is that $C$ is estimated more reliably from source data and reused in the target domain after adapting $T_d$, $g_d$ and $\eta_d$. We evaluate this hypothesis empirically rather than assume it holds exactly.

Given $n_{\mathcal{S}}$ labelled samples from the source domain $\mathcal{S}$ and $n_{\mathcal{T}} \ll n_{\mathcal{S}}$ from the target domain $\mathcal{T}$, we seek $\hat{F}_{\mathcal{T}}$ minimising $\mathbb{E}_{u \sim P_{\mathcal{T}}}[\ell(\hat{F}_{\mathcal{T}}(u), F_{\mathcal{T}}(u))]$. Three features of the pair make this hard, and each governs one design decision:

**F1 (unknown scale).** The output scale ratio $g_{\mathcal{S}}/g_{\mathcal{T}}$ is not fixed by the platform constants. Besides $\frac{1}{2}\rho S$ it depends on the velocity scale of the released kinematics, which for the robotic wing are on a resampled time base (Appendix ), and on the coefficient level of each platform, which the simulator does not reproduce exactly.

**F2 (disjoint supports).** The supports of $P_{\mathcal{S}}$ and $P_{\mathcal{T}}$ are near-disjoint in the derivative coordinates.

**F3 (incommensurate time).** Sampling rates and stroke frequencies differ by more than an order of magnitude.

*Realised inputs.* The predictor does not consume $u$ pointwise. It consumes a window of $w$ consecutive phase points carrying four channels, $(\alpha, |v|, \dot{\alpha}, \ddot{\alpha})$, from which $\dot{v}$ is recoverable by finite differencing the $|v|$ channel across the window. Supplying $\dot{v}$ as a fifth channel is therefore redundant given $w \geq 3$, and we omit it; the kinematic state (8) remains the right object for the physical argument of Section .

## *Phase-domain representation*

This addresses F3. For a trajectory with dominant stroke frequency $f_0$, define the phase map $\varphi(t) = (f_0 t) \bmod 1$ and the resampling operator

$$\Pi_{n_\varphi}[u](j) = u\Big(t\big(\tfrac{j}{n_\varphi}\big)\Big), \qquad j = 0, \ldots, n_\varphi - 1, \tag{10}$$

placing $n_\varphi$ samples uniformly on one stroke. The window operator extracts $w$ consecutive phase points cyclically,

$$\begin{aligned} W_j &= \Big[\, \Pi_{n_\varphi}[u]\big((j+r) \bmod n_\varphi\big) \,\Big]_{r=-\lfloor w/2 \rfloor}^{+\lfloor w/2 \rfloor} \\ &\in \mathbb{R}^{w \times 4}. \end{aligned} \tag{11}$$

**Lemma 1.** Frequency invariance. *For any two trajectories with stroke frequencies $f_0^{(1)} \neq f_0^{(2)}$, the windows defined by* (11) *span the same fraction $w/n_\varphi$ of a stroke, and offset $r$ corresponds to the same phase increment $r/n_\varphi$ in both.*

**Proof.** $\Pi_{n_\varphi}$ is defined on $\varphi \in [0, 1)$, which is dimensionless and normalised by $f_0$ by construction. The physical duration of a window, $w/(n_\varphi f_0)$, differs between trajectories, but no quantity in (11) depends on it.

Lemma 1 is what makes a fixed-width window admissible across domains. An encoder over physical time would see receptive fields covering a small fraction of a stroke on one platform and a full stroke on the other. The representation also fixes the input dimension at $wd_u$ without a recurrent encoder, which matters when $n_{\mathcal{T}}$ is of the order of $10^2$ cycles. On a robot with a phase-locked wing controller, $\varphi$ and $f_0$ are available from the commanded kinematics, so the representation requires no additional sensing.

The discarded frequency is returned as conditioning rather than lost. Each window carries

$$
\begin{aligned}
c &= \left[f_0,\ A_\phi,\ A_\alpha,\ \Delta\psi\right] \in \mathbb{R}^4, \\
p(j) &= \left[\cos\tfrac{2\pi j}{n_\varphi},\ \sin\tfrac{2\pi j}{n_\varphi},\ \cos\tfrac{4\pi j}{n_\varphi},\ \sin\tfrac{4\pi j}{n_\varphi}\right],
\end{aligned}
\tag{12}
$$

the cycle-level condition—frequency, stroke and pitch amplitudes, stroke-to-pitch phase lead—and a phase encoding $p(j) \in \mathbb{R}^4$ continuous at $j = 0$.

*Sign convention.* The first channel of $u$ is the *signed* angle of attack. Since $C_N$ is odd, $C(-\alpha, \cdot) = -C(\alpha, \cdot)$, so a predictor receiving $|\alpha|$ must recover $\operatorname{sign} F$ from the remaining inputs. On a periodic trajectory the only available surrogate is $p(j)$, and the map $j \mapsto \operatorname{sign} \alpha$ is a property of the pitch schedule, hence domain-specific. Section measures the consequence.

## *Factorised predictor*

This addresses F1 and F2. The predictor for domain $d$ is

$$
\begin{aligned}
\hat{F}_d(W, c, p) &= g_d \cdot \mathcal{L}\big(h,\, c,\, p\big) + \eta_d, \\
h &= \tanh\big(\mathbf{A}_d \operatorname{vec}(W) + \beta_d\big) \in \mathbb{R}^{d_h},
\end{aligned}
\tag{13}
$$

with $\mathbf{A}_d \in \mathbb{R}^{d_h \times w d_u}$, $\beta_d \in \mathbb{R}^{d_h}$ and $(g_d, \eta_d) \in \mathbb{R}^2$ domain-private. We write $\mathcal{A}_d(W) = \tanh(\mathbf{A}_d \operatorname{vec}(W) + \beta_d)$ for the domain encoder. The shared operator is

$$
\begin{aligned}
\mathcal{L}(h, c, p) &= \mathbf{w}^\top z_3 + b_4, \\
z_k &= \sigma\big(\mathbf{W}_k z_{k-1} + b_k\big), \quad k = 1, 2, 3,
\end{aligned}
\tag{14}
$$

with $z_0 = [h; c; p]$, $\sigma$ the SiLU nonlinearity, $\mathbf{W}_1 \in \mathbb{R}^{m \times (d_h + 8)}$ and $\mathbf{W}_{2,3} \in \mathbb{R}^{m \times m}$. The three modules realise R1–R3 of Section in order (Figure 2). With $w = 9$, $d_u = 4$, $d_h = 32$ and $m = 64$, the encoder has 1,184 parameters, the law operator 11,009 and the output scale 2, for 12,195 per domain.

**Proposition 1.** Identifiability of the output calibration. *Suppose the target response satisfies $F_{\mathcal{T}}(u) = g_{\mathcal{T}}\, C(T_{\mathcal{T}}(u)) + \eta_{\mathcal{T}}$ for a known shared operator $C$ and known input map $T_{\mathcal{T}}$. If two labelled target samples produce distinct shared responses, $(g_{\mathcal{T}}, \eta_{\mathcal{T}})$ is uniquely identifiable in the noise-free setting. If $\eta_{\mathcal{T}} = 0$ is known a priori, one labelled sample with $C(T_{\mathcal{T}}(u)) \neq 0$ suffices to identify $g_{\mathcal{T}}$.*

**Proof.** For two samples the output equations form the linear system

$$
\begin{bmatrix} C(T_{\mathcal{T}}(u_1)) & 1 \\ C(T_{\mathcal{T}}(u_2)) & 1 \end{bmatrix}
\begin{bmatrix} g_{\mathcal{T}} \\ \eta_{\mathcal{T}} \end{bmatrix}
=
\begin{bmatrix} F_{\mathcal{T}}(u_1) \\ F_{\mathcal{T}}(u_2) \end{bmatrix},
\tag{15}
$$

whose matrix is nonsingular exactly when $C(T_{\mathcal{T}}(u_1)) \neq C(T_{\mathcal{T}}(u_2))$. When $\eta_{\mathcal{T}} = 0$ the claim follows from $g_{\mathcal{T}} = F_{\mathcal{T}}(u)/C(T_{\mathcal{T}}(u))$.

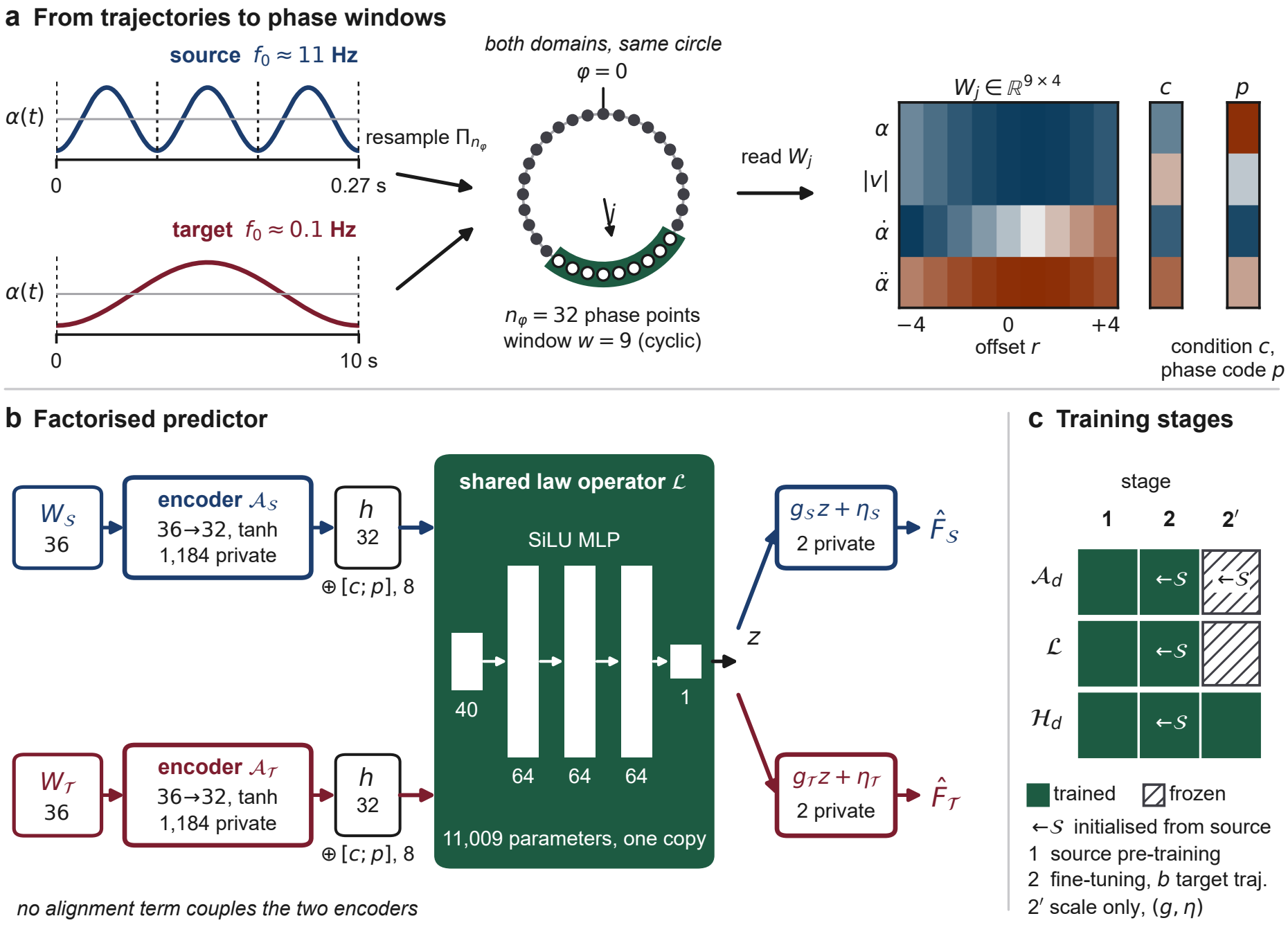

**Figure 2. Method.** (a) Two trajectories whose stroke frequencies differ by about two orders of magnitude are cut into cycles (dashed), resampled to $n_\varphi = 32$ points on a common phase circle, and read out as cyclic windows $W_j$ of $w = 9$ points carrying four kinematic channels; each window is accompanied by the cycle condition $c$ and the phase code $p$ (Section ). Curves and cell values are schematic. (b) The factorised predictor: a private encoder $\mathcal{A}_d$ per platform, a shared law operator $\mathcal{L}$ whose weights both data flows traverse, and a private affine output map $\mathcal{H}_d$; tensor sizes and parameter counts are annotated. (c) Parameter groups that are trained, initialised from the source ($\leftarrow \mathcal{S}$) or frozen in Stage 1 (source pre-training), Stage 2 (fine-tuning on $b$ target trajectories) and Stage $2'$ (scale-only calibration) of Section .

The proposition describes the calibration capacity of the factorised model. It is not a claim that two target samples suffice under noise, model misspecification, or an imperfectly estimated target encoder; in practice the affine output map is fitted from all available calibration samples using the robust objective (23).

Two further properties of the factorisation are worth stating.

*The encoder is deliberately capacity-limited.* $\mathcal{A}_d$ is a single affine map followed by a fixed nonlinearity, so it is not expected to represent the $\alpha$-dependence of (3) independently of $\mathcal{L}$. This is a design choice rather than a theoretical guarantee: a deeper encoder could absorb more of the response into the domain-private path, reducing what is actually transferred. Section reports what happens when the factorisation is abandoned entirely.

*Output calibration remains a two-parameter problem.* The output map stays affine regardless of the encoder, so adapting amplitude and offset requires fitting two scalars rather than retraining. Section measures the cost of omitting this step.

## *Distribution alignment conflicts with law sharing*

The dominant paradigm for unsupervised adaptation adds a penalty driving the two domains' representations to a common distribution:

$$
\begin{aligned}
\min_{\mathbf{A}_{\mathcal{S}},\mathbf{A}_{\mathcal{T}},\mathcal{L}} \; & \mathbb{E}_{P_{\mathcal{S}}}\big[\ell(\hat{F}_{\mathcal{S}}, F_{\mathcal{S}})\big] \\
& + \lambda\,\mathcal{D}\Big((\mathcal{A}_{\mathcal{S}})_{\#}P_{\mathcal{S}} \,\Big\|\, (\mathcal{A}_{\mathcal{T}})_{\#}P_{\mathcal{T}}\Big),
\end{aligned} \tag{16}
$$

with $\mathcal{D}$ an MMD (Long et al. 2015), a moment discrepancy (Sun and Saenko 2016), an adversarial divergence (Ganin et al. 2016), or a subspace distance (Chen et al. 2021; Nejjar et al. 2023), and $(\cdot)_{\#}$ denoting the push-forward of a distribution. The second term contradicts the first whenever the domains operate at different points of the law. Let $\mathcal{A}_{\mathcal{S}}, \mathcal{A}_{\mathcal{T}} : \mathcal{U} \to \mathcal{Z}$ and $\mathcal{L} : \mathcal{Z} \to \mathbb{R}$, and consider the two conditions

$$
\mathcal{L}\big(\mathcal{A}_d(u)\big) = C(u) \;\text{ for } P_d\text{-a.e. } u,\; d \in \{\mathcal{S}, \mathcal{T}\}, \tag{17}
$$

$$
(\mathcal{A}_{\mathcal{S}})_{\#}P_{\mathcal{S}} = (\mathcal{A}_{\mathcal{T}})_{\#}P_{\mathcal{T}}, \tag{18}
$$

which we call *law consistency* and *alignment*, respectively.

**Proposition 2.** Incompatibility. *If (17) and (18) both hold, then $C_{\#}P_{\mathcal{S}} = C_{\#}P_{\mathcal{T}}$: the domains induce identical distributions over the response.*

**Proof.** By (17), $C = \mathcal{L} \circ \mathcal{A}_d$ holds $P_d$-almost everywhere, so pushing forward, $C_{\#}P_d = \mathcal{L}_{\#}(\mathcal{A}_d)_{\#}P_d$ for each $d$. Writing $Q$ for the common measure in (18), $C_{\#}P_{\mathcal{S}} = \mathcal{L}_{\#}Q = C_{\#}P_{\mathcal{T}}$.

**Corollary 1.** *If $C_{\#}P_{\mathcal{S}} \neq C_{\#}P_{\mathcal{T}}$, then (17) and (18) cannot hold simultaneously. Any $\lambda > 0$ in (16) therefore trades law fidelity against alignment, and in the limit $\lambda \to \infty$, where (18) is enforced exactly, (17) must fail on a set of positive measure.*

The premise is checkable from data alone, since $C$ depends on $\alpha$ through (3) and the two domains realise different angle-of-attack distributions; Section reports the test. Corollary 1 makes a falsifiable prediction: penalties that enforce (18) strictly should degrade in $\lambda$, while penalties satisfiable without matching distributions should be insensitive to it. Section tests both.

*Remark.* The proposition does not assert that alignment is always harmful. It isolates the condition under which it is: the domains must differ in *where on the law* they operate, not merely in how their inputs are scaled. If $P_{\mathcal{S}}$ and $P_{\mathcal{T}}$ differ by a nuisance transformation leaving $C_{\#}P_d$ invariant—a change of sensor gain, say—alignment remains consistent with (17).

## *A quantitative bound on law distortion*

Proposition 2 is qualitative: exact law consistency and exact alignment cannot both hold. Trained models satisfy neither exactly, and what matters in practice is how much law fidelity a given degree of alignment costs. We now bound that cost.

Let $W$ denote the 2-Wasserstein distance on probability measures with finite second moment (Villani 2009). Throughout this subsection the representation is the full input of the shared operator, $\mathcal{A}_d(u) = (h, c, p) \in \mathcal{Z}$ with $h$ the encoder output of (13), so that $\mathcal{L} \circ \mathcal{A}_d$ is the predictor before output scaling; alignment penalties act on the component $h$. For each domain let $C_d : \mathcal{U} \to \mathbb{R}$ be its (normalised) response—the proofs below do not require $C_{\mathcal{S}} = C_{\mathcal{T}}$—and define the representation and response distributions

$$\mu_d := (\mathcal{A}_d)_{\#} P_d, \qquad \nu_d := (C_d)_{\#} P_d, \tag{19}$$

the *law distortion*

$$\varepsilon_d := \left\| \mathcal{L} \circ \mathcal{A}_d - C_d \right\|_{L^2(P_d)}, \tag{20}$$

the *response separation* $\Delta := W(\nu_{\mathcal{S}}, \nu_{\mathcal{T}})$, and the *representation distance* $\delta := W(\mu_{\mathcal{S}}, \mu_{\mathcal{T}})$. $\Delta$ depends on the data alone and not on any model; $\delta$ is what an alignment penalty seeks to reduce. All moments are finite here: $h \in [-1, 1]^{d_h}$, $c$ and $p$ are bounded, and the responses have finite variance.

**Lemma 2.** Distortion controls the push-forward distance. *For each d,* $W\big(\mathcal{L}_{\#}\mu_d,\ \nu_d\big) \leq \varepsilon_d$.

**Proof.** The pair $\big(\mathcal{L}(\mathcal{A}_d(u)),\, C_d(u)\big)$ with $u \sim P_d$ has marginals $\mathcal{L}_{\#}\mu_d$ and $\nu_d$, so it is a coupling of the two. $W^2$ is the infimum of the expected squared transport cost over all couplings, hence $W^2(\mathcal{L}_{\#}\mu_d, \nu_d) \leq \mathbb{E}_{P_d}\big[(\mathcal{L}(\mathcal{A}_d(u)) - C_d(u))^2\big] = \varepsilon_d^2$.

**Theorem 1.** Distortion under exact alignment. *If* $\mu_{\mathcal{S}} = \mu_{\mathcal{T}}$*, then* $\varepsilon_{\mathcal{S}} + \varepsilon_{\mathcal{T}} \geq \Delta$. *In particular,* $\max(\varepsilon_{\mathcal{S}}, \varepsilon_{\mathcal{T}}) \geq \Delta/2$.

**Proof.** Let $\mu$ be the common representation distribution. By the triangle inequality and Lemma 2, $\Delta \leq W(\nu_{\mathcal{S}}, \mathcal{L}_{\#}\mu) + W(\mathcal{L}_{\#}\mu, \nu_{\mathcal{T}}) \leq \varepsilon_{\mathcal{S}} + \varepsilon_{\mathcal{T}}$.

**Theorem 2.** Distortion under partial alignment. *If* $\mathcal{L}$ *is Lipschitz with constant* $\mathrm{Lip}(\mathcal{L})$ *on a set containing the supports of* $\mu_{\mathcal{S}}$ *and* $\mu_{\mathcal{T}}$*, then*

$$\varepsilon_{\mathcal{S}} + \varepsilon_{\mathcal{T}} \ \geq \ \Delta - \mathrm{Lip}(\mathcal{L})\, \delta. \tag{21}$$

**Proof.** By the triangle inequality,

$$\begin{aligned} \Delta \leq {} & W(\nu_{\mathcal{S}}, \mathcal{L}_{\#}\mu_{\mathcal{S}}) + W(\mathcal{L}_{\#}\mu_{\mathcal{S}}, \mathcal{L}_{\#}\mu_{\mathcal{T}}) \\ & + W(\mathcal{L}_{\#}\mu_{\mathcal{T}}, \nu_{\mathcal{T}}). \end{aligned}$$

The first and last terms are bounded by $\varepsilon_{\mathcal{S}}$ and $\varepsilon_{\mathcal{T}}$ (Lemma 2). For the middle term, push an optimal coupling $\pi$ of $(\mu_{\mathcal{S}}, \mu_{\mathcal{T}})$ forward under $\mathcal{L} \times \mathcal{L}$: the result couples $\mathcal{L}_{\#}\mu_{\mathcal{S}}$ and $\mathcal{L}_{\#}\mu_{\mathcal{T}}$ at cost $\int |\mathcal{L}(x) - \mathcal{L}(y)|^2 \, \mathrm{d}\pi \leq \mathrm{Lip}(\mathcal{L})^2\, \delta^2$.

**Corollary 2.** Critical alignment strength. *The bound* (21) *is informative exactly when* $\delta < \delta^\star := \Delta/\operatorname{Lip}(\mathcal{L})$. *Below* $\delta^\star$, *every further reduction of the representation distance raises the lower bound on the total law distortion at rate* $\operatorname{Lip}(\mathcal{L})$.

Four remarks place these results.

*Relation to Proposition 2.* With $\varepsilon_{\mathcal{S}} = \varepsilon_{\mathcal{T}} = 0$, Theorem 1 gives $\Delta = 0$, i.e. $\nu_{\mathcal{S}} = \nu_{\mathcal{T}}$, since $W$ is a metric. The theorems therefore strictly generalise the proposition and quantify Corollary 1.

*Relation to prior bounds.* Zhao et al. (2019) show, for classification, that any invariant representation incurs a joint error bounded below by a function of the Jensen–Shannon distance between the label marginals. Theorems 1 and 2 are the regression counterpart in $W$, with an explicit Lipschitz trade-off when alignment is partial. What is specific to the physical setting is the interpretation: $\Delta > 0$ means the platforms operate at different points of the same law, and $\Delta$ is computable before any model is trained.

*Which penalties the bound constrains.* Theorem 2 involves the representation distance, so it constrains an alignment penalty only insofar as the penalty reduces it. Penalties act on the encoder output $h$, which lies in the compact set $[-1, 1]^{d_h}$. There, penalties that are metrics on distributions and metrise weak convergence—MMD with a characteristic kernel (Gretton et al. 2012; Sriperumbudur et al. 2010), the energy distance (Székely and Rizzo 2013; Sejdinovic et al. 2013), and the Sinkhorn divergence (Cuturi 2013; Feydy et al. 2019)—drive the distance between the $h$-marginals to zero as they are driven to zero. Moment penalties such as CORAL, and subspace penalties such as RSD and DARE-GRAM, vanish on sets of distinct distributions and can be small while the $h$-marginals remain far apart. Adversarial alignment minimises a Jensen–Shannon divergence only in the limit of an optimal discriminator (Ganin et al. 2016). The theorem therefore predicts that, within a sweep of $\lambda$, law distortion should rise as the representation distance falls for the first class of penalties, and makes no such prediction for the second. Section tests this.

*Scope.* $\varepsilon_d$ is a distortion on the training distribution of domain $d$, not a generalisation error. We claim that alignment of the first class provably damages the fit of the shared law; the link from distortion to target accuracy is established empirically in Section .

## *Training objective*

Let $\theta = (\mathbf{W}_{1:3}, \mathbf{w}, b_{1:4})$ denote the shared law parameters and $\psi_d = (\mathbf{A}_d, \beta_d, g_d, \eta_d)$ the private parameters of domain $d$.

**Stage 1 (source).** With $H$ the Huber loss (Huber 1964) with threshold 1,

$$
\begin{aligned}
(\hat{\theta}, \hat{\psi}_{\mathcal{S}}) = \arg\min_{\theta, \psi_{\mathcal{S}}} \; & \frac{1}{n_{\mathcal{S}}} \sum_{i=1}^{n_{\mathcal{S}}} H\Big(\hat{F}_{\mathcal{S}}(W_i, c_i, p_i; \theta, \psi_{\mathcal{S}}) - y_i\Big) \\
& + \omega \|\theta\|_2^2.
\end{aligned}
\tag{22}
$$

No term couples the domains: by Corollary 1 and Theorem 2, such a term is counterproductive here.

**Stage 2 (target fine-tuning),** $b > 0$**.** Initialise $\psi_{\mathcal{T}} \leftarrow \hat{\psi}_{\mathcal{S}}$ and minimise the same objective over $(\theta, \psi_{\mathcal{T}})$ on the $b$ available target trajectories, starting from $\hat{\theta}$.

**Stage 2$'$ (scale-only calibration).** When target labels are used only to set the output scale, we freeze $\hat{\theta}$ together with $(\mathbf{A}_{\mathcal{T}}, \beta_{\mathcal{T}}) \leftarrow (\hat{\mathbf{A}}_{\mathcal{S}}, \hat{\beta}_{\mathcal{S}})$ and solve for two scalars:

$$
\begin{aligned}
(\hat{g}_{\mathcal{T}}, \hat{\eta}_{\mathcal{T}}) &= \arg\min_{g,\eta} \sum_{i=1}^{n_{\mathrm{cal}}} H\big(g\, z_i + \eta - y_i\big), \\
z_i &= \mathcal{L}\big(\mathcal{A}_{\mathcal{T}}(W_i), c_i, p_i; \hat{\theta}\big),
\end{aligned}
\tag{23}
$$

a two-parameter convex problem which by Proposition 1 is the minimal adaptation consistent with (9).

We distinguish this from strict zero-shot transfer. Equation (23) consumes target labels $y_i$, so it is not label-free; it is label-*cheap*, in that the labels enter through exactly two degrees of freedom rather than through the full parameter vector. Strict zero-shot transfer would reuse $(\hat{g}_{\mathcal{S}}, \hat{\eta}_{\mathcal{S}})$ unchanged, which requires the two platforms to share a force scale—an assumption Section shows to be false here. Section reports both settings.

*Normalisation.* Scales are estimated on the source training split and applied unchanged. Neither inputs nor targets are centred: (1) and (5) vanish at $|v| = 0$ and $\alpha = 0$, and an affine shift would destroy these constraints. Appendix gives the estimators and the reason the target scale uses an interquartile range rather than a percentile of $|y|$.

# Experimental setup

## *Platforms*

*Source domain.* A rigid flat-plate wing pair flapping about a fixed base in air, simulated in the Unity engine at $500\,\mathrm{Hz}$ with forces from (1)–(5) computed per wing at an aerodynamic reference point (Figure 1a). Each episode draws five kinematic parameters independently: flapping frequency, stroke amplitude, pitch amplitude, pitch centre and stroke-to-pitch phase lead. The body is constrained in all six degrees of freedom so the recorded force is purely aerodynamic. Referenced to wing-tip speed, the source operates at $\mathrm{Re} = 4.2$–$9.5 \times 10^3$ and $k = 0.21$–$0.48$ (Appendix ). Configuration, calibration and randomisation ranges are in Appendix .

*First target platform.* The public dataset of Bayiz and Cheng (2021a): $548$ trajectories of a dynamically scaled robotic wing (Figure 1b), chord $60\,\mathrm{mm}$ and tip radius $235\,\mathrm{mm}$, driven through stroke, deviation and pitch by three servos and instrumented with a six-axis load cell at the wing root. The wing is submerged in mineral oil ($\rho = 800\,\mathrm{kg\,m^{-3}}$, $\nu = 6 \times 10^{-6}\,\mathrm{m^2\,s^{-1}}$), and the flapping frequency of each trajectory is chosen to hold $\mathrm{Re} = 1000$. Trajectories are generated from the Berman–Wang parameterisation (Berman and Wang 2007), giving a wide spread of stroke, deviation and pitch schedules. Each is released as $470$ samples at $25\,\mathrm{Hz}$, with wing weight, buoyancy and sensor bias removed by the original authors (Bayiz and Cheng 2021b).

Two properties of the release need care. The channel ordering follows the paper's Figure 5 rather than its Equation 3.2, and the channel labelled *velocity* is an angular rate on a resampled time base; Appendices and document both.

*Second target platform.* The public dataset of Mazharmanesh et al. (2021): a single rigid flat-plate wing of chord $34\,\mathrm{mm}$ and tip radius $122\,\mathrm{mm}$—the same chord as the simulator—flapping in a water tank (Figure 1c) at $\mathrm{Re} = 3600$ (radius-of-gyration reference with an implied $\nu = 8.9 \times 10^{-7}\,\mathrm{m^2\,s^{-1}}$; $4.4 \times 10^3$ at the wing tip with $\nu = 1.0 \times 10^{-6}$, Appendix ), instrumented with a six-axis load cell at the wing root. Kinematics are fixed throughout: sinusoidal stroke of $120^\circ$ peak-to-peak at $0.254\,\mathrm{Hz}$, with a trapezoidal pitch schedule holding $45^\circ$ through the translation phase. What varies is a uniform vertical inflow, swept over $21$ settings from $J_{\mathrm{Vert}} = -1$ (downward, equal to the wing's reference speed) to $+1$ (upward). Wing weight, buoyancy and inertia were removed by the original authors; the inertial contribution, measured separately in air, amounts to roughly a quarter of the signal, so its removal matters.

This platform differs from the first in ways that make it a harder test. Its Reynolds number falls between those of the simulator and the robotic wing. Its kinematics are a single fixed schedule rather than a randomised family, so the mapping from phase to angle of attack is identical in every trajectory. And the inflow produces wake–wing interaction that the simulator cannot represent at all: Mazharmanesh et al. (2021) report that for $0.3 \leq J_{\mathrm{Vert}} \leq 0.7$ the preceding stroke's wake is carried back into the wing's path, displacing the measured effective angle of attack from its theoretical value by up to $42^\circ$.

Recovering instantaneous forces from the release required reproducing the authors' processing chain—inertia subtraction, weight and buoyancy correction, coordinate transformation and phase alignment. Appendix documents the reproduction and the checks that caught four errors in it, none of which raised an exception.

## *Data assembly and protocol*

*Assembly.* All three platforms are windowed as in Section with $n_\varphi = 32$ and $w = 9$, giving 1,329,920 source, 12,896 robotic-wing and 11,328 water-tank windows from 41,560, 403 and 354 detected stroke cycles. Each platform is normalised by its own $p_{95}(|x|)$, so that the private adapters face inputs of comparable numerical range and the private scales absorb what remains. Of the 548 robotic-wing trajectories, 183 contain at least two complete cycles and are used; on average a target trajectory contributes 2.2 cycles. Splits are by trajectory, never by window, since windows within a cycle overlap by $8/9$. Appendix gives the counts and split sizes.

*Metric and protocol.* We report $R^2$ of the predicted wing-normal force on held-out target test trajectories, averaged over 5 seeds (8 for ablations, 15 for the reduced-frequency study). The target budget $b$ is the number of target training trajectories with force labels. All baselines share our architecture and source pre-training and differ only in adaptation strategy, so comparisons isolate the strategy.

*Baselines.* *Alignment* baselines add a penalty to (22): CORAL (Sun and Saenko 2016), MK-MMD (Long et al. 2015), DANN (Ganin et al. 2016), RSD (Chen et al. 2021) and DARE-GRAM (Nejjar et al. 2023), using the authors’ released loss implementations; we also evaluate importance weighting on the condition vector (Shimodaira 2000). For the bound analysis of Section we add two penalties that are metrics on distributions, the Sinkhorn divergence (Feydy et al. 2019) and the energy distance (Székely and Rizzo 2013). *Fine-tuning* baselines adapt the pre-trained model to the $b$ target trajectories: head-only, BitFit (Ben Zaken et al. 2022), LP-FT (Kumar et al. 2022), C-Mixup (Yao et al. 2022), adapter-only (updating only $\mathcal{A}_{\mathcal{T}}$, in the spirit of Houlsby et al. 2019), WiSE-FT (Wortsman et al. 2022), LoRA (Hu et al. 2022) and L2-SP (Li et al. 2018); *from scratch* trains the same architecture on the target trajectories alone.

*Hyperparameter selection.* Each baseline’s alignment weight is searched over $\{0.01, 0.1, 1, 10\}$ and selected on the target validation split. This uses target labels and so favours the alignment baselines; it makes their failure to improve on the source-only model (Section ) a conservative finding. Appendix lists all remaining hyperparameters. Training uses AdamW (Loshchilov and Hutter 2019) on a single AMD MI250X GPU.

# Results

## *The two domains obey the same law*

Before any learning we verify that transfer is physically possible. Converting force to $C_N \propto F/|v|^2$, binning by $|\alpha|$, and absorbing the overall scale with a single least-squares factor, the two curves coincide over the overlap $\alpha \in [26.6^\circ, 88.9^\circ]$: Pearson $\rho = 0.983$ and shape $R^2 = 0.960$ (Figure 3). Each half-stroke separately gives $\rho = 0.966$ and $0.953$ ($R^2 = 0.923$ and $0.903$, 24 bins each), so the agreement is not an artefact of averaging over the two halves; the finer binning leaves fewer samples per bin, which accounts for the slightly lower values. Any subsequent failure is therefore a property of the learner, not of the physics.

## *The premise of Corollary 1 holds*

Corollary 1 applies when $C_{\#}P_{\mathcal{S}} \neq C_{\#}P_{\mathcal{T}}$. The two platforms realise different angle-of-attack distributions (Table 1), and since $C$ depends on $\alpha$ through (3), the induced response distributions differ: a two-sample Kolmogorov–Smirnov test gives $D = 0.146$ with $p < 10^{-300}$. Alignment and law consistency are therefore incompatible here, and the alignment sweeps below should show the predicted degradation.

## *Scale-only calibration*

We first consider the regime in which target labels are used only to set the output scale: the law and encoder are frozen after source pre-training and the two scalars of (23) are fitted on the target training split. This is label-cheap but not label-free, and we report it as such. Our model reaches $R^2 = 0.761$ (Figure 4a), and no alignment method improves on it significantly. The two regression-specific methods come closest—RSD at $0.768$ (paired $t$-test against ours: $p = 0.365$, higher on $3/5$ seeds) and DARE-GRAM at $0.719$—while classification-derived methods fall well behind.

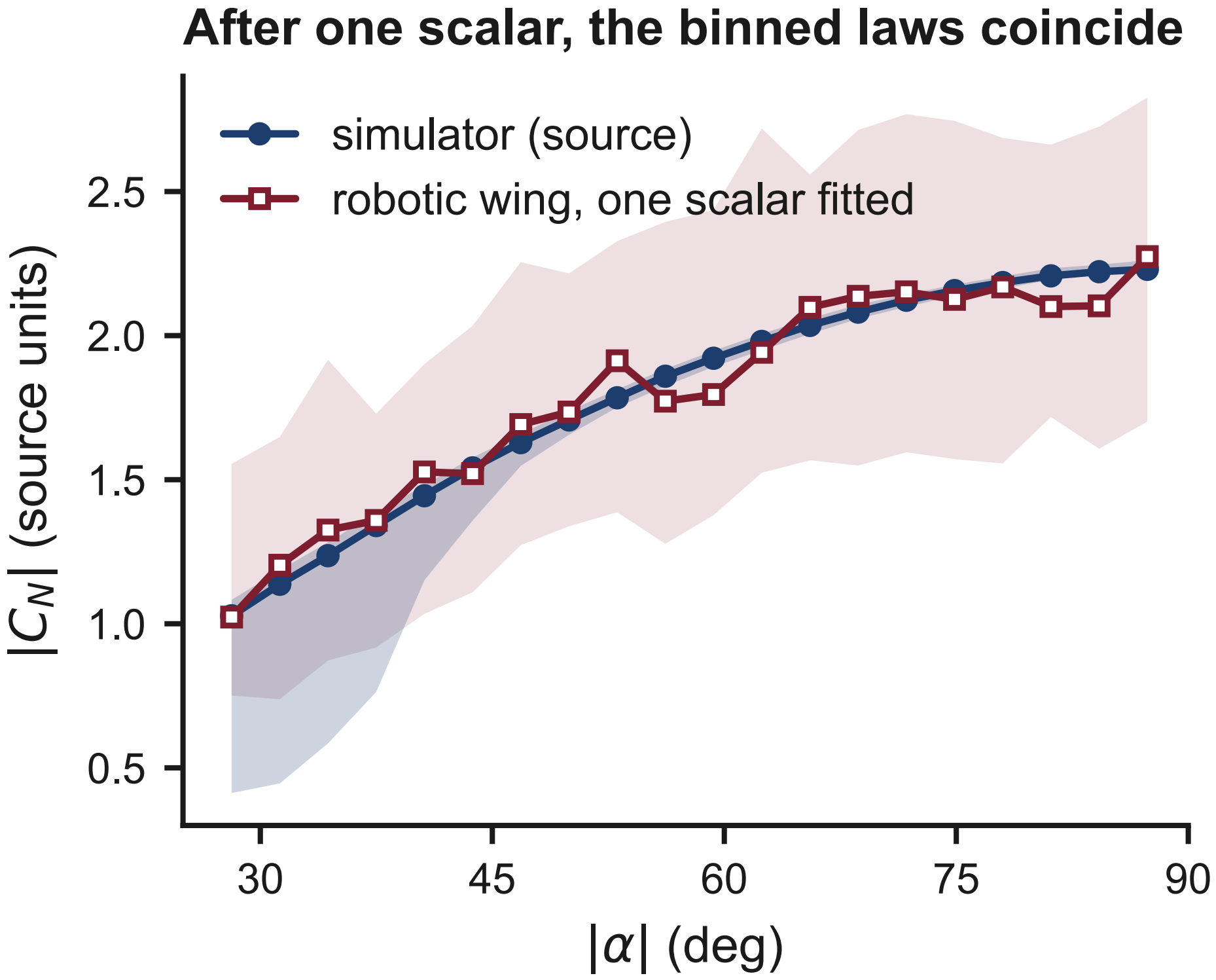

**Figure 3. The two platforms obey the same law.** Normal-force coefficient $|C_N| \propto |F|/|v|^2$ binned by $|\alpha|$ over the overlap of the two domains ($26.6^\circ$–$88.9^\circ$, $20$ bins). The robotic-wing curve is multiplied by the single least-squares factor that absorbs the overall scale. Lines: bin medians; shaded bands: interquartile range.

**Table 1. Angle-of-attack distributions differ**, establishing $C_\# P_{\mathcal{S}} \neq C_\# P_{\mathcal{T}}$. Values in radians; $|C_N|$ induced through (3).

| | $p_5$ | median | $p_{95}$ |
|---|---|---|---|
| source, $\alpha$ | $-1.507$ | $-0.408$ | $+1.498$ |
| target, $\alpha$ | $-2.164$ | $+0.056$ | $+2.153$ |
| source, $\lvert C_N \rvert$ | $0.995$ | $1.930$ | $2.908$ |
| target, $\lvert C_N \rvert$ | $1.241$ | $2.484$ | $3.340$ |

Importance weighting on the condition vector reaches $0.753$, close to but not above our model. This is consistent with Proposition 2: reweighting alters which source samples the law is fitted on, but does not force the representations to coincide, so it neither helps nor actively destroys the law.

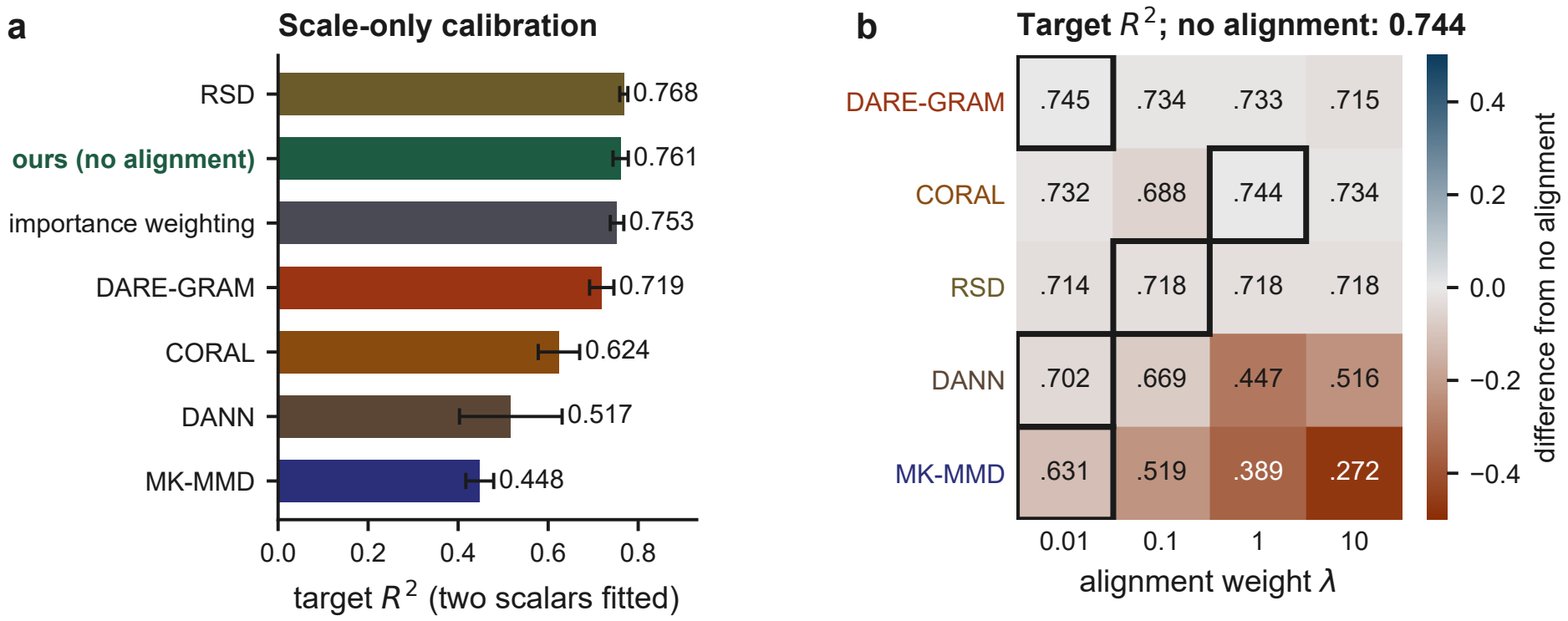

**Figure 4. Distribution alignment does not help.** (a) Scale-only calibration (only the two output scalars fitted on the target training split); mean $\pm$ s.d. over $5$ seeds, with each method's alignment weight selected on the target validation split. (b) Target $R^2$ for each alignment weight $\lambda$ (single seed, short schedule). Cell colour encodes the difference from the alignment-free model trained under the same schedule ($R^2 = 0.744$); the best weight of each method is outlined. Values in Tables 15 and 16.

The uncalibrated column is the strict zero-shot setting: the source output calibration $(\hat{g}_{\mathcal{S}}, \hat{\eta}_{\mathcal{S}})$ is reused unchanged and no target label is seen. It gives $R^2 = -2.79$. The law itself has been learnt correctly—two scalars recover the entire deficit—but it is expressed in source units, and the two platforms do not share a force scale. This quantifies the price of the scale mismatch that Section predicts, and shows that the minimum viable adaptation here is two degrees of freedom rather than zero.

## *Alignment strength: testing the qualitative prediction*

Corollary 1 predicts that penalties enforcing (18) strictly degrade in $\lambda$, while penalties satisfiable without matching distributions remain insensitive. Figure 4b bears out both. MK-MMD falls monotonically from $0.631$ to $0.272$ across four decades, and DANN falls from $0.702$ to $0.447$ at $\lambda = 1$ and $0.516$ at $\lambda = 10$. RSD, which aligns only principal angles and can be satisfied by subspaces of differing measure, is identical to three decimals for $\lambda \geq 0.1$. MK-MMD, DANN and DARE-GRAM attain their best value at the weakest setting, RSD is flat, and CORAL is non-monotone. No method exceeds the source-only model by more than $0.001$ at any weight.

## *Testing the quantitative bound*

Theorem 2 turns the qualitative prediction into an inequality, and its measurable form can be checked on trained models. We train $105$ models—seven alignment penalties (MK-MMD, Sinkhorn, energy distance, CORAL, DARE-GRAM, DANN and RSD), five weights $\lambda \in \{0.1, 0.3, 1, 3, 10\}$ and three seeds—together with $30$ models without an alignment term (source-only and importance weighting, which are invariant to $\lambda$), and measure $\Delta$, $\varepsilon_{\mathcal{S}}$, $\varepsilon_{\mathcal{T}}$, $\delta$ and $\mathrm{Lip}(\mathcal{L})$ for each. Responses use the empirical definition $C_d = F_d/s_d$; $\delta$ is estimated by the sliced Wasserstein distance on the encoder output and $\mathrm{Lip}(\mathcal{L})$ by an empirical difference-quotient estimator (Appendix ). Because $\Delta$ and $\varepsilon_d$ are computed on responses normalised by $s_d$, the Lipschitz term enters as $\mathrm{Lip}(\mathcal{L})\,\delta/\max(s_{\mathcal{S}}, s_{\mathcal{T}})$, with $1/\max(s_{\mathcal{S}}, s_{\mathcal{T}}) = 0.437$ on the full source. Normalising each domain by its own scale gives the two domains different effective law operators, so the check tests the theorem's prediction—distortion floored by the response separation, the floor moving with $\Delta$—rather than the inequality in the form proved (Appendix ).

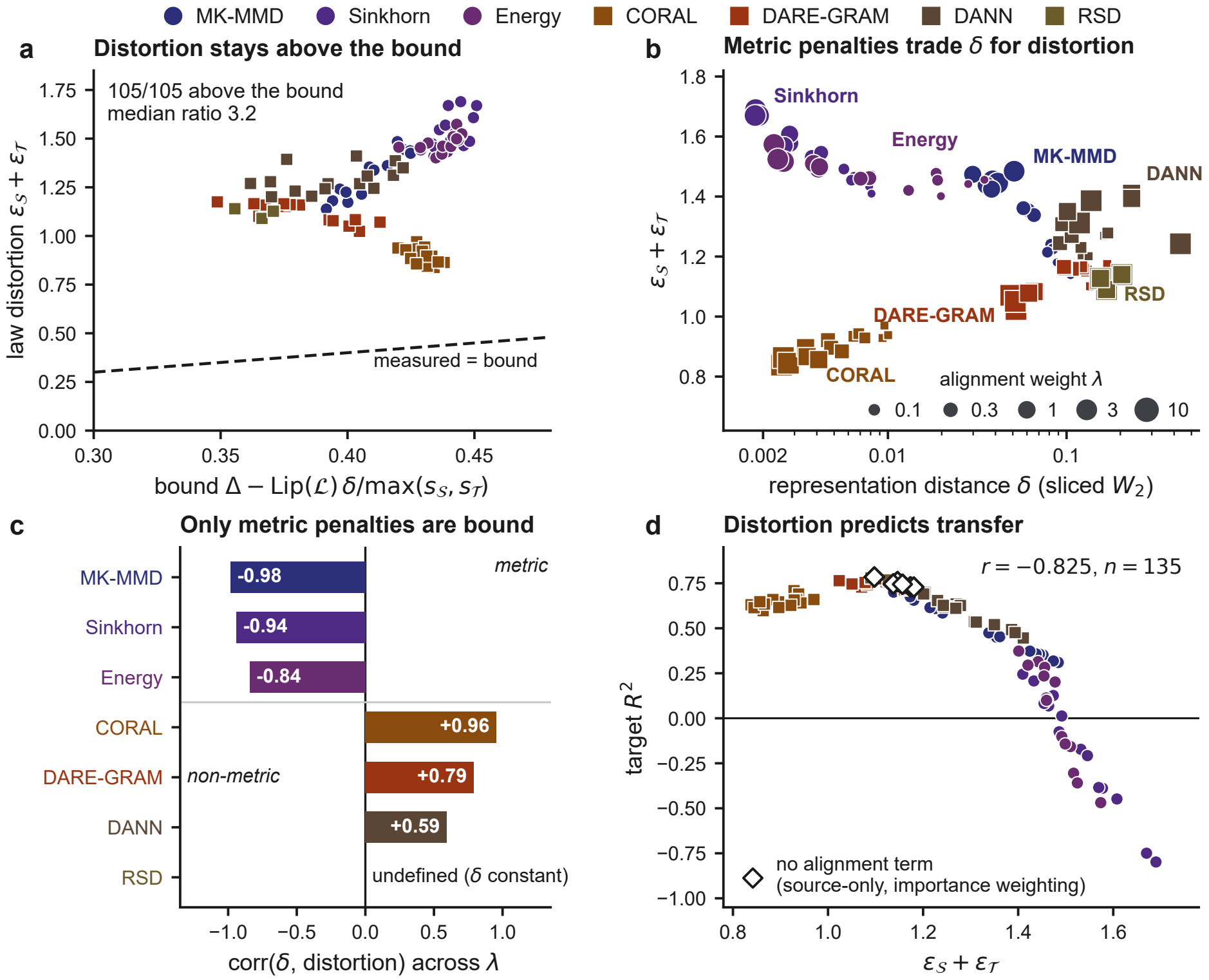

**Figure 5. Testing Theorem 2 on trained models.** (a) Measured total law distortion $\varepsilon_{\mathcal{S}} + \varepsilon_{\mathcal{T}}$ against the bound $\Delta - \mathrm{Lip}(\mathcal{L})\,\delta/\max(s_{\mathcal{S}}, s_{\mathcal{T}})$ computed from the same model's estimates, for $105$ models (seven penalties, $\lambda \in \{0.1, 0.3, 1, 3, 10\}$, three seeds); the dashed line marks equality. (b) Representation distance $\delta$ against total distortion; marker area encodes $\lambda$. (c) Correlation between $\delta$ and total distortion across the five values of $\lambda$ (seed means) for each penalty. (d) Total distortion against target $R^2$ for all $135$ models of the sweep, including $30$ models without an alignment term (open diamonds). Circles: penalties that are metrics on distributions; squares: moment, subspace and adversarial penalties.

*The bound holds and is not loose.* All $105$ penalised models lie above the computed bound (Figure 5a). The ratio of the measured total distortion to the computed bound has median $3.2$ and minimum $1.9$, so the bound is within a small factor of what is attained rather than orders of magnitude below it. The response separation is nearly constant across models ($\Delta = 0.443$–$0.458$), as it should be for a data quantity. All three estimator approximations raise the computed bound (Appendix ), so each biases the check towards failure.

*The penalties split into the two predicted classes.* Across each method's sweep of $\lambda$, the correlation between $\delta$ and the total distortion separates the penalties exactly as Section predicts (Figure 5b, c). The three penalties that are metrics on distributions all show strong negative correlations: as alignment reduces $\delta$, distortion rises. The three moment, subspace and adversarial penalties show positive correlations, so they do not move the models along the trade-off the theorem describes. Over this sweep ($\lambda \geq 0.1$) RSD returns, seed for seed, the same model at every $\lambda$, so its correlation is undefined, as expected for a penalty that can be satisfied without moving the representation distributions. No method violates the bound, and the classification was reproduced in two independent runs.

*Sinkhorn is the decisive case.* The Sinkhorn divergence minimises an entropic approximation of the very quantity $\delta$ that appears in the theorem. Across its sweep, $\delta$ falls monotonically from $0.008$ to $0.002$ while the total distortion rises from $1.439$ to $1.677$ and the target $R^2$ falls from $0.19$ to $-0.77$: the law is destroyed precisely as the theorem predicts.

*How $\delta$ is made small matters.* Averaged over their sweeps, Sinkhorn and CORAL reach nearly the same representation distance ($\delta = 0.0046$ and $0.0056$) with very different outcomes ($R^2 = -0.22$ and $0.65$). Sinkhorn makes $\delta$ small by moving the two distributions together, at the cost of the law. CORAL makes it small by contracting the representation: across its sweep the Lipschitz constant of $\mathcal{L}$ rises from $6.5$ to $14.0$ as the law operator compensates for the compression, and the product $\mathrm{Lip}(\mathcal{L})\,\delta$ remains about twice that of Sinkhorn ($0.050$ against $0.022$ on average). A small $\delta$ is therefore not by itself evidence of alignment; what enters the bound is the product.

*From distortion to transfer.* Across all $135$ models, total distortion correlates with target $R^2$ at $r = -0.825$ (Figure 5d). For the first class of penalties the causal chain is complete: reducing $W(\mu_{\mathcal{S}}, \mu_{\mathcal{T}})$ forces law distortion up (Theorem 2), and law distortion predicts worse transfer. The second class degrades for other reasons. DANN, for instance, degrades with $\lambda$ (Figure 4b) without the negative $\delta$–distortion relation; its degradation lies outside what Theorem 2 explains. The analysis rests on the empirical response definition. A physics-based surrogate, $C = |v|^2 C_N(\alpha)$, gives uniformly positive correlations, and Appendix explains why that uniformity signals a flawed measurement rather than a finding.

*Changing $\Delta$ moves exactly the penalties the bound constrains.* A source-diversity ablation run for another purpose (Section , Table 22) varies the quantity Theorem 2 depends on. Restricting pre-training to the $60$ most tightly clustered source episodes moves the response separation, averaged over the three metric penalties, from $\Delta = 0.513$ to $0.350$, and the bound falls by the same amount, from $0.492$ to $0.331$: the Lipschitz term is only $0.012$–$0.024$ on either side. Both subsets estimate $\Delta$ from $60$ episodes, which places the random subset above the full-source value for the same three penalties ($0.451$) through the upward small-sample bias of plug-in Wasserstein estimates; with equal sample sizes the comparison between subsets is unaffected. The bound holds in all $24$ runs (four penalties, two subsets, three seeds).

Accuracy improves for the three penalties inside the theorem's scope—by $0.116$ (MK-MMD), $0.181$ (Sinkhorn) and $0.136$ (energy distance), all significant after Bonferroni correction across nine methods—and for nothing else; the six methods outside it move by at most $0.07$, none significantly.

Law distortion falls with the bound: for the three metric penalties the summed distortion drops from $1.440$ to $1.213$ ($0.22$–$0.24$ for each penalty), against a $0.16$ fall in the bound. Splitting it by domain shows where the gain comes from. The source term falls for every method, metric and non-metric alike, by $0.07$–$0.23$—a narrower training set is easier to fit, and that has nothing to do with $\Delta$. It is also invisible in $R^2$, which is measured on the target alone. The target term is where the two families separate. It falls by $0.134$, $0.088$ and $0.088$ for Sinkhorn, MK-MMD and energy distance, and moves by at most $0.016$ for the six methods outside the theorem's scope. Only the first group gains in $R^2$, and Sinkhorn, whose target term falls most, gains most. Calibration does not absorb the difference: the fitted output gain changes by at most $7\%$ between subsets ($0.635$ against $0.660$ for Sinkhorn, $0.469$ against $0.437$ for MK-MMD).

Theorem 2 marks out which penalties are exposed to $\Delta$. All three inside that scope responded, none of the six outside it did, and the response arrived through the target term of the distortion the theorem bounds.

## *Few-shot transfer*

Figure 6a gives the main comparison. Our method with full fine-tuning is best at $b = 128$ ($0.958$) and within noise of the best method at every smaller budget. The gain over training from scratch on the same target data ranges from $+0.080$ to $+0.113$ $R^2$ and is realised by $5/5$ seeds at every budget, so the sign of the effect is not in question; its magnitude is largest in the small-budget regime where transfer matters most. With $b = 16$ trajectories, about $35$ stroke cycles of measured force, the transferred model reaches $R^2 = 0.888$, a level that training from scratch does not reach with $128$ trajectories ($0.865$).

The variance structure is informative. At $b = 4$ the standard deviation across seeds is $0.062$ for our method and $0.093$ from scratch, both dominated by which four trajectories the seed happens to draw. By $b = 128$ both fall to $0.002$, and the ordering of methods becomes stable.

Three groups emerge. Methods that freeze the law (head-only, BitFit) saturate near $0.77$ regardless of budget, confirming that target data cannot be exploited without adapting the shared operator. Methods that adapt the law are statistically indistinguishable from full fine-tuning in the mid-budget regime. L2-SP has the highest mean at $b \in \{32, 64\}$ and a nominally significant paired advantage at $b = 16$ ($p = 0.046$), but the advantage is not consistent across budgets—our method is higher at $b = 128$—and we read these differences as noise rather than a systematic effect.

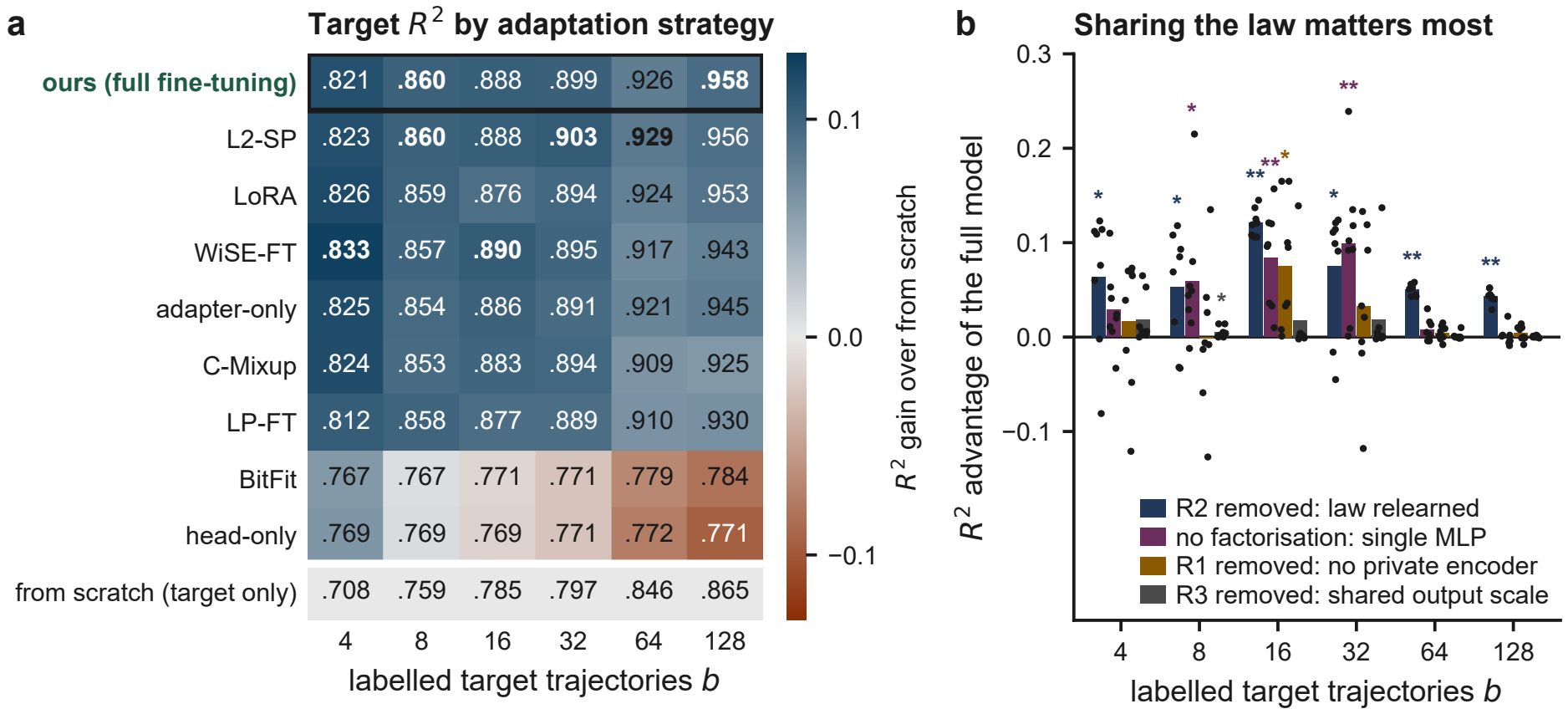

**Figure 6. Few-shot transfer and architecture ablation.** (a) Mean target $R^2$ over $5$ seeds for each adaptation strategy (rows) and number $b$ of labelled target trajectories (columns). Cell colour encodes the gain over training the same architecture from scratch on the same target data (bottom row); the best strategy in each column is set in bold, and our method is outlined. (b) $R^2$ advantage of the full architecture over each ablated variant: bars are means over $8$ seeds, dots individual seeds; every variant is pre-trained independently. Paired $t$-test: $^{*}p < 0.05$, $^{**}p < 0.01$. Values in Tables 18 and 19; per-seed ablation values in Table 23.

## *A second target platform*

The water-tank platform of Section tests transfer under conditions the first target does not probe: a single fixed kinematic schedule rather than a randomised family, and a flow containing wake–wing interaction absent from the simulator.

*What is learnable at all.* Absolute $R^2$ on a new platform is not interpretable without knowing how much of the force its inputs can explain. Here that is answerable exactly. The schedule never changes, so the pair (inflow ratio, phase) determines the motion completely, and grouping on it partitions the data into sets whose members share an input identically. The within-group variance is irreducible, and gives

$$R^2_{\max} = 0.526$$

(Appendix ). Nearly half the variance survives conditioning on the full kinematics. That residue is stroke-to-stroke variation at identical commanded conditions, which Mazharmanesh et al. (2021) also report and remove by averaging 20 strokes per setting. A transfer experiment cannot average: it needs independent samples.

**Table 2. Transfer to the water-tank platform.** Mean $R^2$ over $5$ seeds. The last row is relative to the exact ceiling $R^2_{\max} = 0.526$ (Appendix ).

| | target cycles $b$ | | | | | |
|---|---|---|---|---|---|---|
| Method | 4 | 8 | 16 | 32 | 64 | 128 |
| From scratch | .162 | .198 | .254 | .251 | .245 | .246 |
| Head-only | −.493 | −.493 | −.493 | −.493 | −.493 | −.493 |
| Adapter-only | .165 | .188 | .237 | .229 | .250 | .253 |
| C-Mixup | .258 | .311 | .350 | .350 | .362 | .363 |
| L2-SP | .262 | .317 | .346 | .352 | .370 | **.375** |
| Ours (full FT) | .262 | .317 | .346 | .349 | .370 | .374 |
| *gain over scratch* | +.100 | +.119 | +.092 | +.098 | +.125 | +.128 |
| *seeds favouring ours* | 5/5 | 5/5 | 5/5 | 5/5 | 5/5 | 5/5 |
| *% of ceiling* | 50 | 60 | 66 | 66 | 70 | 71 |

No comparable figure is available for the robotic wing, whose randomised pitch schedule means no state repeats. We therefore use this ceiling to judge our method *on this platform*, and compare the two platforms by a measure that needs no ceiling.

*The gain is large.* Our method reaches $71\%$ of the ceiling against $47\%$ for training from scratch (Table 2), with every seed favouring it at every budget ($p < 10^{-4}$ at $b = 128$). Where direct fitting recovers under half of what is learnable, transferring the law closes nearly half of the remaining gap.

*Comparing the two platforms.* Reduction in residual variance needs no ceiling and is therefore the only measure available on both: $69\%$ on the robotic wing against $17\%$ on the water tank. Measured against the water tank's own ceiling, our method closes $46\%$ of the gap left by direct fitting—a figure with no counterpart on the robotic wing, where the achieved score ($0.958$) exceeds the instantaneous-state ceiling and falls within the spread of window-based nearest-neighbour estimates (Appendix ). Using that score as its own denominator would make the comparison circular, so we do not. The ordering is nonetheless robust to the choice of ceiling. Granting the robotic wing the least favourable value, $R^2_{\max} = 1$, its gap closure is $69\%$, still above the water tank's $46\%$ against its own ceiling. At that ceiling the gap-closure measure coincides identically with residual reduction, so this is not independent evidence but a statement that the two measures agree in the limit least favourable to the robotic wing.

*Freezing the law no longer works.* On the robotic wing, scale-only calibration reached $R^2 = 0.761$ (Section ). Here it reaches $-0.589$, and head-only fine-tuning sits at $-0.493$ regardless of budget—additional target data cannot help while the law operator is frozen. One difference between the targets is whether they share the source's kinematic family. The robotic wing, like the simulator, randomises its pitch schedule, so the phase-to-incidence mapping is of the same kind. The water tank holds one schedule fixed, and the mapping is different in kind. The law's *structure* still transfers—hence the $24$-point gain once the operator is allowed to adapt—but its parameters must be re-estimated.

*The simulator's missing physics leaves no detectable trace.* We tested whether the gap to the ceiling is attributable to wake capture, which the simulator does not model, by splitting the test set at the boundaries Mazharmanesh et al. (2021) identify ($0.3 \leq |J_{\mathrm{Vert}}| \leq 0.7$ versus outside). The wake-dominated region scores *higher*, not lower ($0.400$ against $0.349$, $p = 10^{-4}$)—but so does training from scratch ($+0.017$, $p = 0.002$), and so does the ceiling itself ($0.518$ against $0.492$). The difference is a property of the data, not of transfer. Grouping instead by inflow magnitude shows the ceiling falling monotonically with $|J_{\mathrm{Vert}}|$ ($0.556$, $0.520$, $0.491$ for $|J| < 0.3$, $0.3$–$0.7$, $> 0.7$), which is the more direct ordering: inflow magnitude measures departure from the source domain, where there is no inflow at all.

## *Which design choices matter*

Figure 6b isolates each requirement of Section by replacing the corresponding module with its negation, holding the adaptation strategy at full fine-tuning. Each variant is pre-trained independently, which adds a second source of seed variance; the comparison is therefore paired within this table, uses eight seeds, and reports differences rather than absolute accuracies (mean differences in Table 19, absolute values in Appendix ).

*R2 (shared law) is essential.* Reversing the roles—sharing the encoder and relearning the law—costs $0.043$–$0.121$ $R^2$ and is significant at *every* budget. This is the largest effect we measure and validates the premise of (9).

*The factorisation helps at intermediate budgets.* A single unfactorised MLP with *more* parameters (15,427 against 12,195) loses $0.059$–$0.099$ $R^2$ for $b \in \{8, 16, 32\}$ ($p < 0.05$), with the gap closing at $b \geq 64$.

*R1 and R3 have small effects under fine-tuning.* Removing the encoder costs $0.075$ at $b = 16$ ($p < 0.05$, $8/8$ seeds) but lies within noise elsewhere and is marginally negative at $b = 8$. Sharing the output scale costs at most $0.019$ and reaches significance only at $b = 8$, where the effect is $0.005$. We therefore do not claim these components improve fine-tuned accuracy. The private scale is nevertheless indispensable when the law is frozen: there the two scalars are the only adjustable parameters, and they carry $R^2$ from $-2.79$ to $0.761$ (Section ).

## *Signed angle of attack*

Section argued that $|\alpha|$ forces a model to recover $\operatorname{sign} F$ from a domain-specific phase-to-sign map. We test this by reassembling both domains with $\alpha$ folded to $|\alpha|$ and rerunning the pipeline; nothing else differs.

The effect inverts the sign of transfer (Table 3). On the source domain the two representations fit almost equally well ($R^2 = 0.9997$ signed, $0.997$ folded), so the sign carries no information the source needs. On transfer they part: $0.916$ against $0.805$, the folded model falling below training from scratch ($0.852$) and below pre-training on shuffled labels ($0.829$). A source model that learned nothing transfers better than one that learned the folded law. The sign is not a detail of the source fit; it is part of the law.

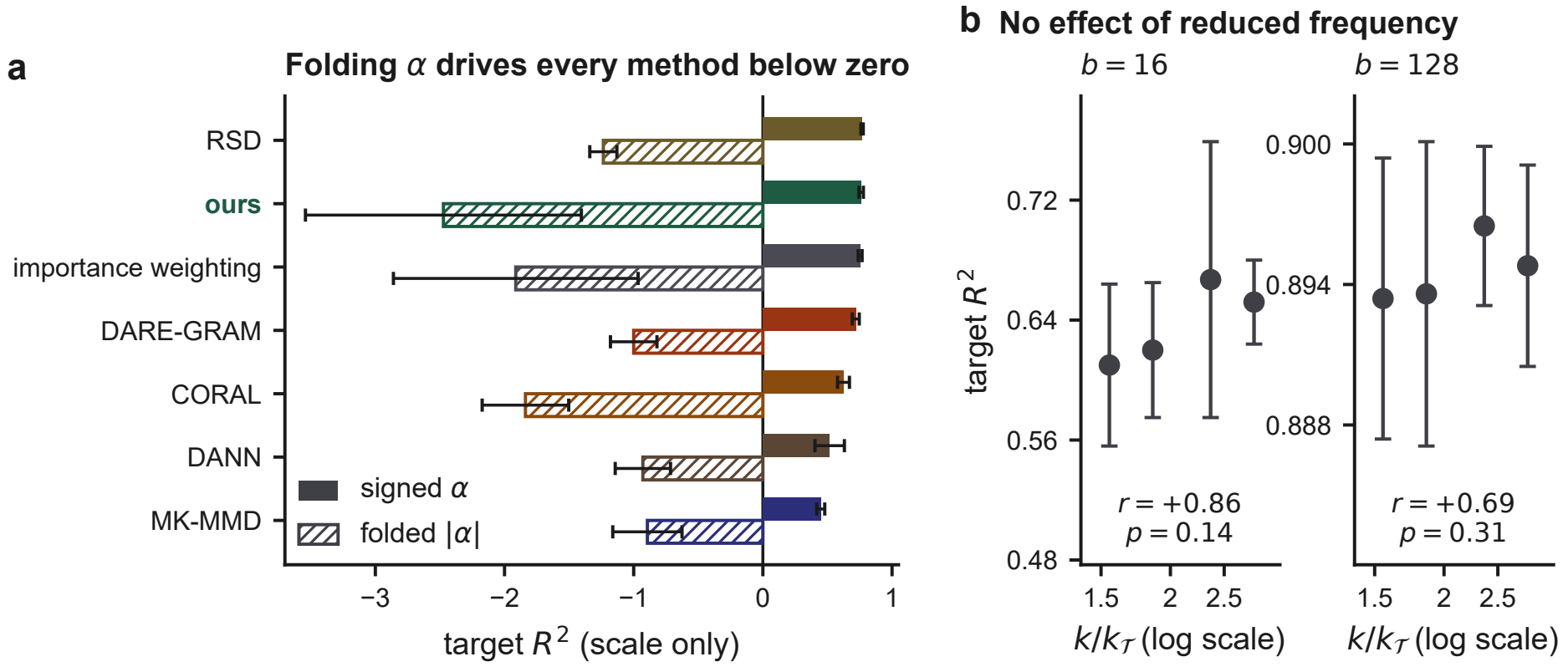

**Figure 7. The sign of $\alpha$ is essential; the reduced-frequency gap is not.** (a) Scale-only calibration with signed $\alpha$ (solid bars) and with $\alpha$ folded to $|\alpha|$ (hatched bars); mean $\pm$ s.d. over $5$ seeds. (b) Transfer from source models pre-trained on four reduced-frequency groups within a $\pm 25\%$ band of tip speed $U$, each subsampled to the same number of training windows; mean $\pm$ s.d. over $15$ seeds at $b = 16$ (left) and $b = 128$ (right), plotted against $k/k_{\mathcal{T}}$ on a log axis, with Pearson $r$ against $|\log(k/k_{\mathcal{T}})|$. Values in Tables 20 and 21.

**Table 3. Signed versus folded angle of attack**, target $R^2$ from the rerun under the corrected channel mapping. Both columns use an identical pipeline; only the sign treatment differs. Budget $b = 128$ target trajectories, median over $5$ seeds, from the controlled sign-treatment protocol (`train_transfer.py`), which is separate from the protocol of Table 18; the source-domain fit is taken from the pre-training logs of the same runs. These runs use $8$ epochs of source pre-training, against $30$ for Table 18; fine-tuning and architecture are identical, which is why the from-scratch baseline agrees ($0.865$) while the transferred result does not ($0.916$ against $0.958$). Scale-only results for all methods are in Figure 7a.

| | signed $\alpha$ | folded $\lvert\alpha\rvert$ |
|---|---|---|
| source-domain fit | 0.9997 | 0.997 |
| random initialisation (target only) | 0.865 | **0.852** |
| shuffled-label pre-training, fine-tuned | 0.860 | 0.829 |
| pre-trained, fine-tuned | **0.916** | 0.805 |

*The constraint is a property of the task, not of our architecture.* Repeating the scale-only comparison of Section on the folded data leaves every method below zero (Figure 7a): seven methods, thirty-five runs, no exception. Our own model falls from $0.761$ to $-2.47$: with the law frozen and only two scalars free, what it learnt is exposed as domain-specific. Since $C_N$ is odd in $\alpha$, the sign of the force is simply absent from the input once $\alpha$ is folded, and no transfer strategy—alignment, reweighting or subspace matching—can restore information that was never supplied. That the alignment methods degrade *less* than the source-only model is consistent with Sections and rather than in tension with them: they sacrifice law fidelity for representational similarity, which limits the propagation of an already incorrect law.

## *Reduced-frequency mismatch within the source domain*

The two platforms differ by only about $1.7\times$ in reduced frequency (Section ), so the between-platform comparison of Section  says little about sensitivity to $k$—and in any case cannot separate $k$ from everything else that differs. Here we vary $k$ *within* the source domain, where all other physical parameters are held fixed by construction, and measure transfer to the target from source models pre-trained on each $k$ group.

The source randomisation makes $k = \pi f c/U$ vary through both $f$ and stroke amplitude, but $k$ and $\mathrm{Re}$ covary: raising the amplitude raises $U$, which lowers $k$ and raises $\mathrm{Re}$ ($\rho = -0.57$ across episodes). Restricting to a narrow band of $U$ breaks this. Inside a band of $\pm 25\%$ around the median $U$, the correlation falls to $-0.01$: $k$ still spans $1.8\times$ while $\mathrm{Re}$ spans $1.15\times$.

A second confound is subtler. Within a band of fixed $U$, $k \propto f$, and episodes have fixed duration—so high-$k$ groups contain proportionally more stroke cycles and more training windows ($2.13\times$ across our four groups). We therefore subsample every group to the smallest group's window count.

No effect survives the controls (Figure 7b). The trend is not monotone—the third group exceeds the fourth—and neither correlation reaches significance. Without the window-count control the same experiment gives $r = +0.98$ ($p = 0.02$) and a monotone ordering across all four groups, which is the effect of training-set size rather than of $k$: $f$ correlates with accuracy at $r = +0.997$, marginally better than $k$ does, and the two are collinear within a fixed-$U$ band.

Referenced to wing-tip speed, the four groups span $k = 0.27$–$0.50$, that is $1.5$–$2.8$ times the target value; the span ($1.8\times$) is comparable to the gap between platforms, and no group matches the target's $k$. Because $k = \pi/(4\Phi\, r_{\mathrm{tip}}/c)$ (Appendix ), the groups differ in effect by stroke amplitude. Within this range, and with the confounds controlled rather than assumed away, unsteadiness does not govern how well the law transfers.

## *Computational cost and deployability*

Our objective (22) contains no alignment term and therefore no overhead (Table 4). Subspace methods pay $16$–$20\times$ per source epoch for the singular value decompositions they require; Appendix  describes the stabilisation needed to make them run at all on our features. Fine-tuning at $b = 128$ takes $5.7\,\mathrm{ms}$ per epoch, and scoring the full target test split takes $0.46\,\mathrm{ms}$ ($4.2 \times 10^6$ windows per second).

For onboard use the relevant figure is the per-prediction cost. A forward pass is one $36 \times 32$ affine map and a $40$–$64$–$64$–$64$–$1$ multilayer perceptron, about $1.2 \times 10^4$ multiply–accumulate operations in total, with $12{,}195$ parameters ($\approx 49$ kB in single precision). The inputs are the commanded wing kinematics and stroke phase, which a phase-locked wing controller already provides (Section ). We have not deployed the model on embedded hardware, so these figures indicate feasibility rather than measured onboard latency.

**Table 4. Computational cost.** Single AMD MI250X GPU; one source epoch over $1.33 \times 10^6$ windows.

| | source epoch | relative |
|---|---|---|
| Ours | 0.39 s | $1.0\times$ |
| CORAL | 1.06 s | $2.7\times$ |
| MK-MMD | 2.75 s | $7.0\times$ |
| RSD | 6.45 s | $16.4\times$ |
| DARE-GRAM | 8.05 s | $20.5\times$ |

# Discussion

## *What the second target adds*

*Transfer is worth more on the first target.* On the robotic wing our method removes 69% of the residual variance left by training from scratch; on the water tank, 17%. The ordering survives normalising the water tank by its own learnable ceiling (46% of that gap closed), since the robotic wing’s figure cannot fall below 69% for any ceiling; at the least favourable ceiling of 1 the two measures coincide (Section ). Within the water tank, where direct fitting recovers under half of the learnable signal, a law transferred from simulation brings the model to 71% of it.

*What has to match.* The law’s structure transfers even where its parameters do not. On the water tank, freezing the law fails ($-0.589$, against 0.761 on the robotic wing), yet allowing the operator to adapt recovers 86% of the gap between the frozen model and the platform’s ceiling. Fluid, Reynolds number and reduced frequency do not separate the two targets (Table 6). Of the explanations for why the parameters must be re-estimated, we tested one and found no effect: narrowing the source’s pitch schedules to about half their spread leaves scale-only calibration on the robotic wing unchanged (0.697 against 0.695, $p = 0.72$; Table 22). Two candidates remain. One is the target’s schedule form, since a single fixed schedule is not reached by narrowing a randomised source. The other is input scaling: scale-only calibration keeps the source encoder, and per-platform normalisation maps a fixed schedule very differently from a randomised family. The second can be tested with existing data, by fitting four per-channel input scales alongside $g$ and $\eta$.

## *When does alignment help?*

Proposition 2 gives a criterion sharper than the usual appeal to a “domain gap”: alignment is consistent with law sharing precisely when the domains induce the same distribution over the response, $C_{\#}P_{\mathcal{S}} = C_{\#}P_{\mathcal{T}}$. In vision, a change of camera or illumination typically leaves the label distribution intact, so the condition holds and alignment is free. Here the domains differ in where on the law they operate, the condition fails, and the penalty must trade against fidelity. We expect the same wherever robotic platforms are related by dimensional scaling rather than by acquisition nuisance: wings of different size or in different fluids, propellers across diameters, legged robots across body mass.

Theorem 2 turns the criterion into a design quantity. The response separation $\Delta$ needs only the few target labels that scale calibration uses anyway, and it is computable before any model is trained. $\Delta = 0$ is necessary for alignment to be free; when $\Delta > 0$, the critical distance $\delta^\star = \Delta/\operatorname{Lip}(\mathcal{L})$ of Corollary 2 marks where a distribution metric penalty begins to cost law fidelity provably, at rate $\operatorname{Lip}(\mathcal{L})$. The experiments add a practical corollary: penalties that do not reduce the Wasserstein distance (CORAL, the subspace methods) escape the bound but bring no benefit either, and can damage the representation by other routes.

## *Reduced frequency is matched to within a factor of two*

Equation (7) records only a $1.7\times$ gap in $k$ between our platforms, despite a difference of about two orders of magnitude in flapping rate. This is structural rather than fortunate: $k$ is fixed by stroke amplitude and aspect ratio (Appendix ), and both are comparable here. The agreement of the binned $C_N(\alpha)$ curves (Section ) is therefore not evidence of insensitivity to unsteadiness. Within the source domain, varying $k$ from $1.5$ to $2.8$ times the target value at fixed $\mathrm{Re}$ and fixed training-set size produces no detectable change in transfer accuracy (Section ). That result required controlling two confounds that are easy to miss—$k$ covaries with $\mathrm{Re}$ through the stroke amplitude, and with training-set size through the cycle count—and without them the same data yield a strong, monotone and spurious effect.

## *Practical guidance for building force models*

Several findings generalise beyond the specific pair studied here, and we state them as recommendations for practitioners identifying force models of new flapping-wing robots.

1. *Test the law before training a learner.* Binning $F/|v|^2$ against $|\alpha|$ and fitting one scalar (Section ) takes minutes and determines whether transfer is possible at all. In our project it would have exposed both the stall-capped coefficient model (Appendix ) and the channel-ordering problem (Appendix ) before any training run.
2. *Audit the semantics of released data.* A quantity expected to be strongly correlated with force, such as the angle of attack, that correlates at $0.003$ indicates a data problem, not a modelling one.
3. *Keep the sign of odd variables.* Folding $\alpha$ to $|\alpha|$ improves single-domain fits and destroys transfer (Section ).
4. *Calibrate scale explicitly.* Two scalars recover the difference between $R^2 = -2.79$ and $0.761$ (Section ); no representation-level method substitutes for them.
5. *Be wary of alignment terms when* $\Delta > 0$*.* Compute $\Delta$ from the calibration labels before adding one.
6. *Control confounds before attributing transfer to a dimensionless group.* Reynolds number and data volume both covary with reduced frequency in a randomised simulator (Section ).

7. *Stabilise baselines before comparing.* Unstabilised SVD-based alignment would have appeared far worse than it is (Appendix ).

## *Limitations*

*Two target platforms, one source.* Proposition 2 and Theorems 1–2 are exact, but their empirical counterparts rest on one source and two targets, and the alignment sweep and bound test use the first target only. The second target confirms the few-shot gain but not the scale-only result, and it runs a single kinematic schedule, so it cannot separate the effect of kinematic family from other platform differences; a source-side test of that explanation found no effect (Table 22). We also examined the in-air flapping-wing dataset of Sharvit et al. (2025); by our estimate inertial loads account for $31.5\%$ of its recorded force, which limits the attainable aerodynamic $R^2$ to about $0.14$, so we did not use it.

*The source is a reduced-order simulator.* The source law is a quasi-steady model with added mass, not a computational-fluid-dynamics solution, and the quasi-steady model alone explains about $60\%$ of the measured target force (Appendix ). What transfers is the structure the simulator shares with the physical wing; fine-tuning supplies the rest.

*Coverage of the stroke-to-pitch phase.* To avoid reversed flow, which our coefficient model does not represent, the source pitch phase lead is restricted to $\pm 0.12$ cycles. This narrows the source coverage of $\Delta\psi$ from $\pm 2.6$ to $\pm 0.70$ radians and is the one condition dimension in which the source does not cover the target (Appendix ).

*Scalar force, fixed base, open loop.* All results concern the wing-normal force of a fixed-base wing, predicted open loop.

*Estimated, not certified, bound quantities.* The bound test uses sliced-Wasserstein and empirical Lipschitz estimates (Appendix ). Their biases push the check towards failure. Because each domain’s response is normalised by its own scale, the check corroborates the qualitative prediction of Theorem 2 rather than certifying the inequality in the form proved (Appendix ), and $\varepsilon_d$ is a training-distribution quantity rather than a generalisation error.

# Conclusion

We studied sim-to-real transfer of an aerodynamic force model between flapping-wing platforms that share physics but differ by dimensional scaling. A model-independent test showed that a simulated wing in air and a dynamically scaled robotic wing in mineral oil obey the same non-dimensional normal-force law. A predictor that represents kinematics in stroke phase and shares only the law operator transfers that law: two calibrated scalars give $R^2 = 0.761$ on the physical platform, and fine-tuning on $128$ trajectories gives $0.958$ against $0.865$ for target-only training, with every seed favouring transfer at every budget. On a second physical platform with a fixed stroke schedule, freezing the law fails but fine-tuning still gains up to $0.13$ over target-only training. Distribution alignment, by contrast, is provably at odds with law sharing when the platforms induce different response distributions; a Wasserstein lower bound on the resulting law distortion held for every model in an alignment sweep and identified which penalties it constrains. For robot designers, the practical message is to test the law, keep the sign of odd variables, calibrate scale explicitly, and compute the response separation before reaching for alignment.

**Table 5.** Source simulator configuration.

| Group | Parameter | Value |
|---|---|---|
| Geometry | wing area $S$ | $3.4 \times 10^{-3}\,\mathrm{m}^2$ |
| | chord $c$ | $0.034\,\mathrm{m}$ |
| | span $b$ | $0.10\,\mathrm{m}$ |
| | aerodynamic reference radius | $0.02\,\mathrm{m}$ |
| Fluid | density $\rho$ | $1.225\,\mathrm{kg\,m}^{-3}$ |
| | kinematic viscosity $\nu$ | $1.5 \times 10^{-5}\,\mathrm{m}^2\,\mathrm{s}^{-1}$ |
| Coefficients (2) | $A_1$ | 1.8 |
| | $A_2$ | 1.8 |
| | $C_{D0}$ | 0.04 |
| Added mass (5) | scaling $\lambda$ | 0.02 |
| | derivative smoothing $\kappa$ | 0.85 |
| | $\lvert\ddot{\alpha}\rvert$ clamp factor $\gamma$ | 2.0 |
| Integration | time step | $2\,\mathrm{ms}$ |
| | episode length | $8\,\mathrm{s}$ (first $0.5\,\mathrm{s}$ discarded) |

## Source simulator

### *Configuration*

The simulator integrates a rigid flat-plate wing pair at $500\,\mathrm{Hz}$ with the body constrained in all six degrees of freedom. Per step and per wing, the sampled flow velocity at the aerodynamic reference point gives $|v|$ and $\alpha$; forces follow (1)–(5).

**Table 6.** Dimensionless parameters, all platforms referenced to wing-tip speed. Robotic-wing values are from the supplementary material of Bayiz and Cheng (2021b); its Reynolds number is held fixed by construction, the flapping frequency being chosen per trajectory to maintain it, and its $k$ is given at the implied stroke amplitude of $65^\circ$ with the range over $40^\circ$–$90^\circ$ in parentheses. Water-tank values follow Mazharmanesh et al. (2021); its stated $\mathrm{Re} = 3600$ uses the radius of gyration and an implied $\nu = 8.9 \times 10^{-7}\,\mathrm{m^2\,s^{-1}}$; at the tip with the viscosity of this table it is $4.4 \times 10^3$.

| | Source | Robotic wing | Water tank |
|---|---|---|---|
| medium | air | mineral oil | water |
| $\rho$ ($\mathrm{kg\,m^{-3}}$) | 1.225 | 800 | 998 |
| $\nu$ ($\mathrm{m^2\,s^{-1}}$) | $1.5 \times 10^{-5}$ | $6.0 \times 10^{-6}$ | $1.0 \times 10^{-6}$ |
| chord $c$ (mm) | 34 | 60 | 34 |
| tip radius (mm) | 100 | 235 | 122 |
| aspect ratio $r_{\mathrm{tip}}/c$ | 2.94 | 3.92 | 3.59 |
| stroke amplitude $\Phi$ ($^\circ$) | 32–72 | 40–90 | 60 (fixed) |
| $\mathrm{Re} = Uc/\nu$ | 4.2–9.5 $\times 10^3$ | $1.0 \times 10^3$ | $4.4 \times 10^3$ |
| $k = \pi f c/U$ | 0.21–0.48 | 0.18 (0.13–0.29) | 0.21 |

## *Dimensionless parameters*

Comparing two platforms requires a common definition of the reference velocity. We follow Bayiz and Cheng (2021b) and use the wing-tip speed throughout; the choice matters, since taking the force-sampling radius instead changes the source Reynolds number by a factor of five. Target geometry and fluid properties are those given in the supplementary material of Bayiz and Cheng (2021b).

Two observations follow (Table 6). Both platforms operate at $\mathrm{Re} \sim 10^3$–$10^4$, where flapping-wing forces are dominated by a stable leading-edge vortex and depend only weakly on $\mathrm{Re}$ (Sane and Dickinson 2002; Nakata et al. 2015). And the reduced frequencies are within a factor of two despite a difference of about two orders of magnitude in flapping rate. The reason is structural: for a periodic stroke the mean tip speed is $U = 4\Phi f r_{\mathrm{tip}}$, so

$$k = \frac{\pi f c}{U} = \frac{\pi c}{4\Phi\, r_{\mathrm{tip}}} = \frac{\pi}{4\Phi\,(r_{\mathrm{tip}}/c)}. \tag{24}$$

The frequency cancels, leaving $k$ fixed by stroke amplitude and aspect ratio—quantities that are comparable here.

*The released time base is resampled.* Computing $\mathrm{Re}$ from the released angular rates gives $1.7 \times 10^3$ rather than the stated $10^3$. The discrepancy is explained in the source: each trajectory was post-processed to $25\,\mathrm{Hz}$ and 470 samples regardless of its physical duration, so the apparent frequency is nominal. Equation (24) is unaffected—$U \propto f$, so a uniform rescaling of the time base cancels—and the implied stroke amplitude, $65^\circ$, falls at the centre of the reported $40^\circ$–$90^\circ$ range. We therefore take $\mathrm{Re} = 10^3$ as stated by the authors and compute $k$ from the released series. Holding $\mathrm{Re} = 10^3$ fixes the physical mean tip speed at $0.1\,\mathrm{m\,s^{-1}}$ for every trajectory, so the physical flapping frequency is about $0.1\,\mathrm{Hz}$ ($0.07$–$0.15$ Hz over $40^\circ$–$90^\circ$), against an apparent $0.16$–$0.27$ Hz in the released time base. The same constraint gives each trajectory's compression factor directly, $s_i = r_{\mathrm{tip}}\,\overline{|\omega|}_i/U$.

**Table 7.** Added-mass calibration, measured on three pilot episodes per setting. $\lambda = 1$ is the analytic value of (5).

| $\lambda$ | $\kappa$ | $\lvert F_{\mathrm{am}}\rvert/\lvert F_{\mathrm{qs}}\rvert$ (median) | $p_{95}\lvert\ddot{\alpha}\rvert$ ($\mathrm{rad\,s^{-2}}$) |
|---|---|---|---|
| 0.80 | 0.30 | 0.694 | $1.2 \times 10^5$ |
| 0.08 | 0.30 | 0.750 | $1.2 \times 10^5$ |
| 1.00 | 0.85 | 7.361 | $1.1 \times 10^4$ |
| 0.02 | 0.85 | **0.139** | $1.9 \times 10^4$ |

*Reading the released velocity channel.* The second channel of `ds_u_raw` is labelled *velocity* in the original figures but is an *angular* rate: it matches $\sqrt{\dot{\phi}^2 + \dot{\theta}^2}$ computed from the released joint angles to $\rho = 0.994$ with unit ratio, and its mean reproduces the dataset's own `ds_mean_u`[1]. Linear quantities derived from it require a reference radius.

## *Added-mass calibration*

Equation (5) requires $\dot{v}$, $\dot{\alpha}$ and $\ddot{\alpha}$, obtained by finite differences at $500\,\mathrm{Hz}$. Second differences of $\alpha$ are severely amplified: unfiltered, their 95th percentile reaches $1.2 \times 10^5\,\mathrm{rad\,s^{-2}}$, an order of magnitude above the physical estimate $|\ddot{\alpha}| \sim \omega|\dot{\alpha}|$. We apply a first-order low-pass

$$\tilde{x}_n = \kappa\,\tilde{x}_{n-1} + (1-\kappa)\,x_n, \qquad f_{\mathrm{cut}} \approx \frac{f_s(1-\kappa)}{2\pi\kappa}, \tag{25}$$

and clamp $|\ddot{\alpha}| \leq \gamma\,\omega\,|\dot{\alpha}|$ with $\omega = 2\pi f_0$. At $\kappa = 0.85$ the cutoff is $14\,\mathrm{Hz}$, close to the flapping frequency, and the filtered 95th percentile falls to $1.9 \times 10^4\,\mathrm{rad\,s^{-2}}$.

The scaling $\lambda$ is set by measuring $|F_{\mathrm{am}}|/(|F_{\mathrm{am}}| + |F_{\mathrm{qs}}|)$ on pilot episodes and targeting $10$–$25\%$ (Table 7). The analytic value $\lambda = 1$ gives $69\%$: the rotational term dominates because $\rho c^3 b\,\ddot{\alpha}$ does not shrink as fast as $\rho S|v|^2$ when the wing is small.

In the final configuration $\mathrm{corr}(F_{\mathrm{am}}, \ddot{\alpha}) = -0.937$, confirming the rotational term is active and that the source law is not a purely instantaneous map.

## *Kinematic randomisation*

Each episode draws five parameters independently (Table 8). The largest pairwise Spearman correlation among them is $|\rho| = 0.19$, and each takes a distinct value in every one of the $260$ episodes.

The pitch phase lead range trades coverage against model validity. A wider range produces richer stroke-to-pitch phase coverage but drives the wing into reversed flow, where our coefficient model (2) folds the trailing-edge case onto the forward branch and is therefore extrapolating (Table 9).

**Table 8.** Per-episode kinematic randomisation.

| Parameter | Distribution | Range | Realised $p_5$–$p_{95}$ |
|---|---|---|---|
| flapping frequency (Hz) | log-uniform | $[4, 15]$ | 4.7–14.5 |
| stroke amplitude ($^\circ$) | uniform | $[32, 72]$ | 32.8–71.5 |
| pitch amplitude scale | log-uniform | $[2.5, 9]$ | 2.7–8.3 |
| pitch centre ($^\circ$) | uniform | $[-20, 20]$ | $-18.0$–$17.9$ |
| pitch phase lead (cycles) | uniform | $[-0.12, 0.12]$ | $-0.11$–$0.11$ |

**Table 9.** Pitch phase lead versus reversed flow, measured over 235 episodes at the wide setting.

| $\lvert$phase lead$\rvert$ (cycles) | episodes | reversed-flow fraction |
|---|---|---|
| $[0.00, 0.10)$ | 53 | 0.304 |
| $[0.10, 0.20)$ | 41 | 0.404 |
| $[0.20, 0.30)$ | 60 | 0.512 |
| $[0.30, 0.45)$ | 81 | 0.596 |
| adopted: $\pm 0.12$ | 260 | 0.003 |

**Table 10. Coefficient models against an independent rigid-wing dataset.** Thirteen pitch amplitudes, $15^\circ$–$75^\circ$. The stall-capped model anticorrelates with the measurements; the leading-edge suction analogy does not.

| Model | $\rho$ | shape $R^2$ |
|---|---|---|
| thin airfoil with stall cap | $-0.302$ | $-0.529$ |
| leading-edge suction, (2) | $+0.803$ | $+0.643$ |
| (2) with induced-angle offset $\delta = 5.9^\circ$ | $+0.994$ | $+\mathbf{0.989}$ |

Adopting $\pm 0.12$ reduces reversed flow from 47% to 0.3% of cycles at the cost of narrowing $\Delta\psi$ coverage from $\pm 2.6$ to $\pm 0.70$ radians. This is the one condition dimension in which the source does not cover the target (Section ).

## *Independent validation of the coefficient model*

We establish the coefficient model of (2) against a third platform, independent of both domains used elsewhere in this work.

Gehrke and Mulleners (2025) report stroke-average lift coefficients for a *rigid* flat-plate flapping wing at thirteen pitch amplitudes spanning $15^\circ$–$75^\circ$, measured in water at $\mathrm{Re} \approx 5 \times 10^3$ with a six-axis load cell. We integrate each candidate coefficient model forward over the same kinematics to obtain a predicted $\bar{C}_L(\alpha_A)$, absorb the overall scale with a single least-squares factor, and compare shapes.

Table 10 separates the two models decisively. The stall-capped model anticorrelates with the measurements, while the leading-edge suction analogy reproduces both the location and the shape of the lift maximum. The residual difference resolves into a single parameter: replacing $\alpha$ with $\alpha - \delta$, $\delta = 5.9^\circ$, raises the shape $R^2$ from $0.643$ to $0.989$. Two alternative single-parameter corrections—scaling the effective angle ($s = 0.87$, $R^2 = 0.950$) and a finite-aspect-ratio factor $\cos^n \alpha$ ($n = -0.41$, $R^2 = 0.967$)—fit less well, identifying the induced angle as the operative mechanism.

An induced-angle offset of this magnitude is expected: the platform has aspect ratio $R/c \approx 2.6$, low enough that downwash from the wing's own wake measurably reduces the effective incidence. The relevant point for Section is that the discrepancy resolves into a *platform parameter* rather than a different functional form, which is the assumption the transfer hypothesis rests on.

The comparison is at the level of stroke-average coefficients; the instantaneous $C_N(\alpha)$ agreement between our two transfer domains is reported in Section .

## *Rejected simulator configurations*

Three configurations were built and rejected before the one reported. We record them because the diagnosis is reusable.

*Thin-airfoil model with stall cap.* With $C_L = \min(a_0\alpha, C_{L,\max})$, $a_0 = 4.2$, $C_{L,\max} = 1.15$, the cap binds at $\alpha = 15.7^\circ$, above which $C_N$ decreases. Since the median operating angle is $71^\circ$, the source law runs opposite to the target's: binned $C_N(\alpha)$ correlates at $\rho = -0.80$ across domains. No transfer method tested recovers from this; adopting (2) raises the correlation to $+0.95$.

*Unscaled geometry.* At $S = 0.34\,\mathrm{m}^2$, $c = 0.34\,\mathrm{m}$ the simulator operates at $\mathrm{Re} \approx 10^5$, two decades above the target. Forces differ by $10^2$ and the phase-domain comparison is dominated by scale mismatch.

*Quasi-steady only.* Omitting (5) yields a source law that is an instantaneous function of $(\alpha, |v|)$. Shuffling the condition vector then leaves source accuracy unchanged ($R^2 = 0.991$ versus $0.988$), indicating no cycle-level dependence at all.

# Target dataset channel mapping

The public release of Bayiz and Cheng (2021a) stores kinematics in `ds_u_raw` with shape $(548, 470, 7)$. The accompanying paper specifies $u = [|v|, \mathrm{AoA}, a_x, a_y, a_z, \dot{\alpha}, \ddot{\alpha}]^\top$ (Bayiz and Cheng 2021b, Eq. 3.2). The stored ordering differs. Reading column 1 as the angle of attack gives a correlation with the normal force of $0.003$, whereas the same paper reports a cross-correlation near $0.75$.

We recovered the mapping by regressing each stored column against quantities derived from `ds_pos`, which the documentation states is the source of `ds_u_raw` (Table 11).

Columns 5 and 6 match $\dot{\psi}$ and $\ddot{\psi}$ to three decimals, fixing them as $\dot{\alpha}$ and $\ddot{\alpha}$. Column 1 matches the angular speed $\sqrt{\dot{\phi}^2 + \dot{\theta}^2}$ computed from the released joint angles at $r = 0.994$ with unit ratio; it is an angular rate rather than a linear speed (Appendix ). Column 0 spans $[-\pi, \pi]$, correlates $0.67$–$0.73$ with all five force and moment channels—matching the reported angle-of-attack cross-correlation of $0.75$—and is the only column with that property. We read column 0 as the signed angle of attack and column 1 as $|v|$, which equals the linear speed up to a constant reference radius.

**Table 11.** Recovered channel mapping for `ds_u_raw`. “Best match” is the derived quantity with the highest absolute correlation. Columns 2–4 are acceleration components not used by our model.

| Column | Range | Best match | $\lvert r \rvert$ | $\lvert r \rvert$ with $F_x$ |
|---|---|---|---|---|
| 0 | $[-3.14, 3.14]$ | $\dot{\phi}$ (stroke rate) | 0.697 | **0.712** |
| 1 | $[0, 1.17]$ | $\sqrt{\dot{\phi}^2 + \dot{\theta}^2}$ | 0.994 | 0.003 |
| 2 | $[-2.96, 3.34]$ | $\ddot{\phi}$ | 0.864 | 0.100 |
| 3 | $[-2.37, 2.88]$ | deviation $\theta$ | 0.439 | — |
| 4 | $[-1.36, 0]$ | $\sqrt{\dot{\phi}^2 + \dot{\theta}^2}$ | 0.964 | — |
| 5 | $[-4.45, 4.41]$ | $\dot{\psi}$ (pitch rate) | **1.000** | 0.148 |
| 6 | $[-12.1, 12.3]$ | $\ddot{\psi}$ (pitch acceleration) | **0.999** | 0.224 |

**Table 12.** Assembled datasets. Episodes are per-wing for the source (bilateral) and per-trajectory for the target.

| | Source | Target |
|---|---|---|
| raw trajectories | 260 | 548 |
| wing-episodes after cycle detection | 590 | 183 |
| detected stroke cycles | 41,560 | 403 |
| phase points per cycle $n_\varphi$ | 32 | |
| window length $w$ | 9 | |
| windows | 1,329,920 | 12,896 |
| train / val / test episodes | 413/88/89 | 128/27/28 |

Two consequences follow. The sign information in column 0 is essential (Section ). And a user who follows the published ordering would read the speed magnitude in place of the angle of attack; we recommend that users of the release verify the ordering with the correlation test above.

## Data assembly, splits and normalisation

Table 12 summarises the assembled datasets. Cycle detection retains only complete cycles. Of 548 target trajectories, 365 yield fewer than two detected cycles and are dropped: the released trajectories are 470 samples at 25 Hz (18.8 s) covering three to five strokes, of which the leading and trailing partial strokes are unusable.

Splits are by trajectory. Windows within a cycle overlap by $8/9$, so a window-level split leaks between train and test.

**Table 13.** Training configuration, identical across methods except where a method's own definition requires otherwise.

| Group | Setting | Value |
|---|---|---|
| Architecture | encoder width $d_h$ | 32 |
| | law operator width $m$ / depth | 64 / 3 |
| | activation | SiLU (adapter: tan |
| | shared parameters | 11,009 |
| | per-domain private parameters | 1,186 |
| Optimisation | optimiser | AdamW |
| | learning rate | $2 \times 10^{-3}$ |
| | weight decay $\omega$ | $10^{-4}$ |
| | schedule | cosine annealing |
| | loss | Huber, threshold |
| Schedule | source epochs | 30 |
| | target epochs | 40 |
| | batch (source / target) | $4096$ / $\min(4096, \max(2$ |
| | early-stopping patience | 10 |
| Alignment baselines | alignment batch | 384 |
| | subspace-method batch (RSD, DARE-GRAM) | 128 |
| | weight search grid $\lambda$ | $\{0.01, 0.1, 1, 10\}$ |
| Method-specific | LoRA rank | 4 |
| | L2-SP coefficient | $10^{-3}$ |

### *Normalisation*

Scales are estimated on the source training split only and applied unchanged elsewhere. Inputs use $s_j = p_{95}(|x_j|)$ per channel; the target uses $s_y = \mathrm{IQR}(y)/1.349$, the Gaussian-consistent robust scale estimator.

Neither is centred, for the reason given in Section . The choice of $\mathrm{IQR}$ over $p_{95}(|y|)$ is not cosmetic. With a fixed base the force is nearly antisymmetric within a stroke, so its distribution is long-tailed; $p_{95}(|y|)$ places $48.9\%$ of source samples inside $|y| < 0.1$, where $\nabla H$ is small enough to stall training. The IQR scale reduces this to $17.2\%$.

## Hyperparameters

### *Alignment weight selection*

Figure 4b and Table 16 report the sweep. Each baseline's reported result uses the $\lambda$ minimising target validation MSE: CORAL $\lambda = 1$, MK-MMD $\lambda = 0.01$, DANN $\lambda = 0.01$, RSD $\lambda = 0.1$, DARE-GRAM $\lambda = 0.01$. Loss magnitudes differ by several decades between methods—CORAL's raw value is $\sim 10^{-6}$ and RSD's $\sim 1$—so each $\lambda$ is applied on top of a per-method normalising constant chosen so that the weighted term is $O(10^{-2})$ at $\lambda = 1$.

### *Bound-verification sweep*

The models of Section  use the same architecture, with one output map shared by both domains, and source schedule (30 epochs) as Table 13, seeds $\{0, 1, 2\}$, and alignment weights $\lambda \in \{0.1, 0.3, 1, 3, 10\}$ applied on top of the per-method normalising constants above. This grid differs from the selection grid of Table 16; it is chosen to resolve the trend in $\delta$ within each method rather than to select a weight.

## Numerical stability of subspace methods

RSD and DARE-GRAM both differentiate through an SVD, which is ill-conditioned when singular values are close. For $U\Sigma V^\top = A$ the reverse-mode gradient contains

$$F_{ij} = \frac{1}{\sigma_j^2 - \sigma_i^2}, \qquad i \neq j, \tag{26}$$

so a separation of $10^{-7}$ amplifies gradients by $5 \times 10^6$. RSD compounds this through $\sin\theta = \sqrt{1 - \cos^2\theta}$, whose derivative $-\cos\theta/\sqrt{1 - \cos^2\theta}$ diverges as $\cos\theta \to 1$—precisely the regime the loss drives towards.

On our features (64-dimensional, $\tanh$-saturated) the ROCm SVD failed to converge within a few hundred steps and the resulting non-finite values propagated into the weights. We stabilise with four measures, none altering the loss definition:

1. clamp $\cos\theta \in [-1 + 10^{-6},\, 1 - 10^{-5}]$, bounding $\sin\theta \geq 4.5 \times 10^{-3}$;
2. clip the gradient norm entering the SVD at unity, via a forward-identity operator;
3. apply `nan_to_num` to feature inputs and backward gradients;
4. restrict the alignment batch to 128 and fall back to double-precision CPU SVD after two GPU failures.

With these, RSD runtime per source epoch falls from 710 s (repeated CPU fallback) to 6.45 s, and its final $R^2$ from NaN to 0.768. We report this because it affects the fairness of the comparison: an unstabilised RSD would have appeared far worse than it is.

## Reproducing the Water-Tank Processing Chain

The release of Mazharmanesh et al. (2021) provides raw load-cell readings and the MATLAB code that turns them into forces. Recovering instantaneous forces meant reimplementing that chain: subtract weight and buoyancy (a polynomial in pitch angle, calibrated by rotating the wing slowly in water), subtract inertia (measured separately in air and phase-averaged over 40 strokes), correct for hydrostatic pressure during vertical travel, rotate into the global frame, and align to the kinematics.

The kinematics are not recorded. They are generated analytically in the original code and aligned to the force signal by locating its first peak, so the reproduction must regenerate them the same way.

*Why the reproduction needs independent verification.* Inertia is about a quarter of the signal, and none of the steps above fails loudly when it is wrong. We therefore checked against the phase-averaged coefficient curves the authors publish alongside the raw data, comparing shape by correlation and magnitude by cycle mean. Four errors surfaced this way, each of which produced output that ran without complaint:

1. *Cycle boundaries off by three quarters of a period.* Taking the rising zero-crossing of the stroke angle places the cycle start at $t/T = 0.75$, because the stroke is a cosine. The authors' $t/T = 0$ is the start of pronation. Correlation against their curves was $-0.90$: the shape was right and the phase was inverted. Using the analytic cycle boundaries directly—the kinematics are generated, not measured, so the boundaries are known exactly—fixed it.
2. *Reference velocity taken as half-amplitude.* The paper's $U_{\mathrm{RoG}} = 2\phi_{\max} f R_{\mathrm{RoG}}$ uses the peak-to-peak stroke amplitude; we first used the cosine half-amplitude, which made $q$ four times too small. The check was the implied viscosity: back-solving from the stated $\mathrm{Re} = 3600$ gave $4.4 \times 10^{-7}\,\mathrm{m^2\,s^{-1}}$ with the half-amplitude and $8.9 \times 10^{-7}$ with the peak-to-peak, against $1.0 \times 10^{-6}$ for water.
3. *Chordwise unit vector of the wrong sign.* The rotation matrix in the original code fixes the body axes, but the chord has a direction (leading to trailing edge) that must be set by the motion. The wrong sign reports $180^\circ - \alpha$ in place of $\alpha$, which mirrors $C_N(\alpha)$ end to end—the translation phase, which holds $45^\circ$, appeared as $135^\circ$.
4. *Angle differences taken without wrapping.* The angle of attack crosses $\pm 180^\circ$, and a plain difference there yields a spurious derivative of $2\pi f_s$. The symptom was a standard deviation a hundred times the $95$th percentile.

Errors 1 and 3 both mirror $C_N(\alpha)$, and both were caught by the same observation: a coefficient that falls with incidence contradicts the leading-edge suction analogy, and contradicts the agreement established in Section . That monotonicity turns out to be a sensitive diagnostic; the stall-capped model rejected in Appendix  failed the same test.

*What the reproduction achieves.* Across the $21$ inflow settings the reproduced curves correlate with the published ones at a median of $0.92$ in shape. Cycle means rise monotonically with inflow ratio, correlating with the authors' values at $0.89$; the overall scale is $0.90$ of theirs, a systematic offset the private output scale absorbs. The residual disagreement concentrates at strong downward inflow, where the effective incidence approaches zero and the forces are small.

*One step deliberately omitted.* The original chain distributes the drift between the first and last seconds of each recording across the vertical travel, as a hydrostatic correction. That drift also contains the genuine dependence of aerodynamic force on operating condition, and removing all of it flattens the trend with inflow ratio that the authors themselves report. Their phase-averaging window spans two cycles, over which the drift is nearly constant and absorbed by the zero; ours spans four, where it is not. We therefore omit the correction and note the choice.

## Estimating What Is Learnable

Reporting $R^2$ on a new platform invites the question of what score would constitute success. A bound on what the inputs can explain answers it, but only where the bound can be computed honestly—which turns out to be one of our two targets and not the other.

*The construction.* Partition the samples by their input and decompose the variance of the force into between-group and within-group parts. Two samples in the same group have the same input; any difference in their measured force cannot be predicted from it. The within-group variance is therefore irreducible, and

$$R^2_{\max} = 1 - \frac{\sum_{\text{groups}} \sum_{i \in \text{group}} (y_i - \bar{y}_{\text{group}})^2}{\sum_i (y_i - \bar{y})^2} \tag{27}$$

bounds any predictor using that input. The bound is only as good as the grouping: it must distinguish inputs the model can distinguish, or it understates what is learnable.

*Where the grouping is exact.* The water-tank platform runs one fixed kinematic schedule, so the pair (inflow ratio, phase) determines the motion completely—and with it every channel of the window, which is a deterministic function of phase. Grouping on that pair is therefore exact, not an approximation: $672$ groups of about $17$ samples each, covering all of the data. It gives

$$R^2_{\max} = 0.526.$$

A $k$-nearest-neighbour estimate on the full $36$-dimensional window agrees at $0.513$ for $k = 16$, as it should when the window carries no information beyond the pair.

*Where it cannot be computed.* The robotic wing randomises its pitch schedule, so no two trajectories repeat a state and exact grouping is impossible. Binning the instantaneous channels $(\alpha, |v|, \dot{\alpha}, \ddot{\alpha})$ at their octiles gives $0.928$, but our model reaches $0.958$—the bound is violated, because the model reads a nine-point window and the binning does not. Nearest-neighbour estimates on the full window drift with $k$ ($0.964$, $0.939$, $0.914$ for $k = 4, 8, 16$) and straddle the achieved score, so they do not settle the matter either: at this dimension and sample count the neighbours are not close enough for the within-neighbourhood variance to be irreducible.

We therefore compute a ceiling for the water tank only. For the robotic wing the only model-independent statement is the trivial one, $R^2_{\max} \leq 1$, which is the least favourable value for any comparison of gap closure. The figure $0.928$ is not used as a ceiling anywhere in the main text; it bounds only predictors restricted to the instantaneous state, which our model is not.

*The window encodes the inflow.* Grouping on (inflow ratio, phase) is the right ceiling only if the model's input distinguishes inflow settings; otherwise the relevant grouping is on phase alone, which explains far less (Table 14). The agreement of the nearest-neighbour estimate on the window with the exact grouping ($0.513$ against $0.526$), and our model's score of $0.374$ exceeding the phase-alone value, both show that it does: inflow changes the relative velocity and effective incidence that the window carries.

**Table 14. Variance explained by progressively richer conditioning**, from (27) with octile binning. These are ceilings only for predictors restricted to the listed quantities. For the water tank the exact grouping on (inflow ratio, phase) supersedes them at $0.526$; for the robotic wing no valid ceiling is available.

| Conditioning on | robotic wing | water tank |
| --- | --- | --- |
| $\alpha$, $\lvert v \rvert$ | 0.848 | 0.458 |
| $+\ \dot{\alpha}$ | 0.911 | 0.484 |
| $+\ \ddot{\alpha}$ | 0.928 | 0.494 |
| phase alone | 0.683 | 0.305 |
| phase and inflow ratio | 0.750 | 0.469 |

*What the water-tank ceiling means.* The last row is the informative one. On the water tank, phase and inflow ratio together determine the motion completely—yet nearly half the variance survives. What remains is stroke-to-stroke variation at identical commanded conditions. The original study measures the same thing, reporting standard deviations across strokes that are largest where the wake interacts with the wing, and removes it by averaging $20$ strokes per condition. A transfer experiment cannot: averaging would leave one sample per condition.

The ceiling is a property of the dataset and the chosen inputs, not of any model. It is a valid denominator *within* the water-tank platform, where our model reaches $71\%$ of it against $47\%$ for training from scratch. Section compares the two platforms by reduction in residual variance, which needs no ceiling.

## Estimating the quantities of Theorem 2

This appendix specifies how $\Delta$, $\varepsilon_d$, $\delta$ and $\mathrm{Lip}(\mathcal{L})$ are estimated for Section , the direction of each estimator's bias, and why the physics-based surrogate response was rejected.

### *Response definition*

The shared response $C$ of Section is not observable. We use the *empirical* definition $C_d(u) = F_d(u)/s_d$, the measured force in domain $d$ divided by its interquartile-range scale $s_d$ (Appendix ). This definition involves no physical model. Theorems 1 and 2 do not require $C_{\mathcal{S}} = C_{\mathcal{T}}$, so a domain-dependent response is admissible; the difference between $C_{\mathcal{S}}$ and $C_{\mathcal{T}}$ is part of what $\Delta$ measures. Normalising both domains by a shared scale instead—$\max(s_{\mathcal{S}}, s_{\mathcal{T}})$ or the source scale, which coincide here because $s_{\mathcal{S}} > s_{\mathcal{T}}$—shrinks the target term of $\varepsilon_{\mathcal{S}} + \varepsilon_{\mathcal{T}}$ by exactly $s_{\mathcal{T}}/s_{\mathcal{S}} = 0.38$ and leaves the sum dominated by the source term, which in the diversity ablation moves alike for metric and non-metric penalties (Section ).

## *Estimators*

*Response separation* $\Delta$. In one dimension the 2-Wasserstein distance has the closed form

$$W^2(\nu_{\mathcal{S}}, \nu_{\mathcal{T}}) = \int_0^1 \left| F_{\nu_{\mathcal{S}}}^{-1}(q) - F_{\nu_{\mathcal{T}}}^{-1}(q) \right|^2 \mathrm{d}q, \tag{28}$$

with $F^{-1}$ the quantile function. We evaluate it from the empirical quantiles of the normalised responses on the training splits. $\Delta$ depends on the data only and is identical for every model.

*Law distortion* $\varepsilon_d$. For each trained model, $\varepsilon_d$ is the root-mean-square difference between the normalised prediction $\big(g\,\mathcal{L}(\mathcal{A}_d(W_i), c_i, p_i) + \eta\big)/s_d$ and $C_d$ over the training windows of domain $d$, with the output gain and offset $(g, \eta)$ shared by both domains in these models: (20) evaluated with the effective operator $(\mathcal{H} \circ \mathcal{L})/s_d$.

*Representation distance* $\delta$. $h$ lives in $\mathbb{R}^{32}$, where the plug-in Wasserstein estimate suffers from the curse of dimensionality. We use the sliced Wasserstein distance (Bonneel et al. 2015),

$$\mathrm{SW}^2(\mu_{\mathcal{S}}, \mu_{\mathcal{T}}) = \int_{\mathbb{S}^{d_h-1}} W^2\big(\theta_\# \mu_{\mathcal{S}}, \theta_\# \mu_{\mathcal{T}}\big)\, \mathrm{d}\sigma(\theta), \tag{29}$$

approximated by averaging one-dimensional closed-form distances over random directions $\theta$. $\delta$ is computed on the encoder output $h$, the component on which alignment penalties act.

*Lipschitz constant* $\mathrm{Lip}(\mathcal{L})$. The product of layer-wise spectral norms bounds $\mathrm{Lip}(\mathcal{L})$ from above but is typically loose by orders of magnitude, which would make (21) vacuous. We instead use an empirical local estimate: sample pairs $(i, j)$ of training windows, form the difference quotients $|\mathcal{L}(h_i, c_i, p_i) - \mathcal{L}(h_j, c_j, p_j)|/\|h_i - h_j\|$, and take their 99th percentile. Since $\Delta$ and $\varepsilon_d$ are evaluated on responses normalised by the platform scales $s_d$, the product enters the check as $\mathrm{Lip}(\mathcal{L})\,\delta/\max(s_{\mathcal{S}}, s_{\mathcal{T}})$, with $1/\max(s_{\mathcal{S}}, s_{\mathcal{T}}) = 0.437$ on the full source.

## *Direction of the estimation biases*

Three approximations separate the reported check from the theorem. First, $\mathrm{SW} \leq W$, because each projection $\theta$ is $1$-Lipschitz. Second, a 99th-percentile difference quotient is no larger than the supremum that defines $\mathrm{Lip}(\mathcal{L})$. Third, $\delta$ is computed on $h$ rather than on the full input $(h, c, p)$ of $\mathcal{L}$, and the distance between marginals is no larger than the distance between the joint distributions. All three reduce the computed product $\mathrm{Lip}(\mathcal{L})\,\delta$ and therefore *raise* the computed lower bound, biasing the check towards failure. Finite-sample plug-in estimates of Wasserstein distances are biased upwards, which acts in the opposite direction. With $10^4$–$10^6$ windows per domain and one-dimensional projections this bias is small against the margin of the check: the smallest computed bound is $0.35$, and the measured distortion exceeds the bound by a factor of at least $1.9$ in all $105$ penalised models.

*What the numerical check establishes.* Theorem 2 is stated for a single operator $\mathcal{L}$ shared by both domains. The quantity we measure departs from that in one respect. The two platforms' forces differ in fluid, size and speed, so they must be normalised before they can be compared, and we normalise each by its own interquartile-range scale $s_d$. The models of the sweep share one output map $\mathcal{H}$ between the domains, so the effective operator is $(\mathcal{H} \circ \mathcal{L})/s_d$, which differs between the domains through $s_d$ alone: $s_{\mathcal{S}}/s_{\mathcal{T}} = 2.62$.

Absorbing that difference into the bound is possible but not useful: the resulting correction is of the same magnitude as $\Delta$ itself, and the bound falls to less than a tenth of the measured distortion, or below zero, depending on how the correction is estimated. We therefore report the check for what it is—a test of the theorem's *qualitative* prediction, that law distortion is floored by the separation of the response distributions and that the floor moves with $\Delta$—rather than a verification of the inequality in the form proved. The classification of Section (Table 17), which is the result we rely on, is independent of this: it rests on $\mathrm{corr}(\delta, \sum \varepsilon)$ within each method, which contains neither $\mathrm{Lip}(\mathcal{L})$ nor the factor $1/\max(s_{\mathcal{S}}, s_{\mathcal{T}})$.

## *Additional penalties*

The Sinkhorn divergence (Cuturi 2013; Feydy et al. 2019) is computed in the log domain for numerical stability, with the entropic regularisation expressed relative to the scale of the batch cost matrix so that a single setting applies across training. The energy distance (Székely and Rizzo 2013) is computed from pairwise Euclidean distances within and between the source and target batches. Both are applied to $h$ with the same weighting scheme as the other penalties (Appendix ).

## *Why the physics-based surrogate response fails*

An alternative is the *physical* definition $C(u) = |v|^2 C_N(\alpha)$ from (1). Under it, every penalty yields a positive correlation between $\delta$ and $\varepsilon_{\mathcal{S}} + \varepsilon_{\mathcal{T}}$ across the five values of $\lambda$ (seed means, as in Table 17): CORAL $+0.98$, DARE-GRAM $+0.94$, energy distance $+0.90$ and Sinkhorn $+0.99$, the last reversing sign relative to the empirical definition ($-0.94$). The uniformity is itself the diagnostic. The quasi-steady model explains only about $60\%$ of the measured force, so under this definition $\varepsilon_d$ measures how closely the output resembles the quasi-steady model, not law fidelity. Strong alignment smooths the output and brings it closer to the smooth quasi-steady curve even as the true error grows. When the approximation error of a physical surrogate is of the same order as the effect being measured, substituting it for an unobservable ground truth yields systematically wrong conclusions. We therefore report only the empirical definition.

# Tabulated results

This appendix gives the exact values plotted in Figures 4, 5, 6 and 7.

**Table 15. Scale-only calibration.** The shared operator and input encoder are frozen; only the two output scalars of (23) are fitted, on the target training split. Mean $\pm$ s.d. over $5$ seeds. “Zero-shot” reuses the source calibration unchanged and sees no target label. Alignment weights are the best of the sweep in Appendix .

| Method | $R^2$ | zero-shot $R^2$ |
|---|---|---|
| MK-MMD | $0.448 \pm 0.031$ | $-1.61$ |
| DANN | $0.517 \pm 0.114$ | — |
| CORAL | $0.624 \pm 0.046$ | $-0.07$ |
| DARE-GRAM | $0.719 \pm 0.027$ | $-3.46$ |
| Importance weighting | $0.753 \pm 0.015$ | — |
| RSD | $0.768 \pm 0.009$ | $-2.83$ |
| Ours (no alignment) | $0.761 \pm 0.017$ | $-2.79$ |

**Table 16. Alignment strength sweep** (single seed, short schedule; used to select each baseline’s weight). Values are $R^2$ on the target test split. The source-only row has no alignment term and is invariant by construction.

| Method | $\lambda = 0.01$ | $0.1$ | $1.0$ | $10.0$ |
|---|---|---|---|---|
| Source-only | $0.744$ (no alignment term) | | | |
| CORAL | $0.732$ | $0.688$ | $0.744$ | $0.734$ |
| MK-MMD | $0.631$ | $0.519$ | $0.389$ | $0.272$ |
| DANN | $0.702$ | $0.669$ | $0.447$ | $0.516$ |
| RSD | $0.714$ | $0.718$ | $0.718$ | $0.718$ |
| DARE-GRAM | $0.745$ | $0.734$ | $0.733$ | $0.715$ |

**Table 17. Theorem 2 constrains penalties that reduce the Wasserstein distance between representations.** Correlation, across the five values of $\lambda$ (seed means), between the representation distance $\delta$ and the total law distortion $\varepsilon_{\mathcal{S}} + \varepsilon_{\mathcal{T}}$.

| Penalty | Statistic matched | $\mathrm{corr}(\delta, \sum \varepsilon)$ |
|---|---|---|
| MK-MMD | kernel mean embedding | $-0.98$ |
| Sinkhorn | entropic optimal transport | $-0.94$ |
| Energy | energy distance | $-0.84$ |
| CORAL | second moments | $+0.96$ |
| DARE-GRAM | inverse Gram matrix | $+0.79$ |
| DANN | adversarial | $+0.59$ |
| RSD | principal angles | — |

## Complete results

All tables in this appendix are generated by `tools/export_tables.py` from the raw result files:

```
python tools/export_tables.py --baselines bl_full.json \
       --ablation abl_full.json --unsigned bl_unsigned.json \
       --out appendix/F_full_results.tex
```

**Table 18. Few-shot transfer.** Mean $R^2$ over $5$ seeds (s.d. in parentheses) against the number $b$ of labelled target trajectories. All methods share our architecture and source pre-training and differ only in adaptation strategy. “From scratch” uses no source data. Per-seed values in Appendix .

| | target trajectories $b$ | | | | | |
|---|---|---|---|---|---|---|
| Method | 4 | 8 | 16 | 32 | 64 | 128 |
| From scratch | .708 (.093) | .759 (.016) | .785 (.027) | .797 (.032) | .846 (.002) | .865 (.002) |
| Head-only | .769 (.016) | .769 (.013) | .769 (.015) | .771 (.015) | .772 (.015) | .771 (.015) |
| BitFit | .767 (.016) | .767 (.013) | .771 (.014) | .771 (.018) | .779 (.015) | .784 (.014) |
| LP-FT | .812 (.036) | .858 (.019) | .877 (.016) | .889 (.007) | .910 (.006) | .930 (.005) |
| C-Mixup | .824 (.061) | .853 (.017) | .883 (.010) | .894 (.006) | .909 (.004) | .925 (.007) |
| Adapter-only | .825 (.047) | .854 (.028) | .886 (.011) | .891 (.017) | .921 (.005) | .945 (.004) |
| WiSE-FT | .833 (.044) | .857 (.025) | .890 (.011) | .895 (.007) | .917 (.007) | .943 (.003) |
| LoRA | .826 (.048) | .859 (.029) | .876 (.012) | .894 (.018) | .924 (.004) | .953 (.002) |
| L2-SP | .823 (.063) | .860 (.026) | .888 (.010) | .903 (.008) | .929 (.008) | .956 (.003) |
| Ours (full FT) | .821 (.062) | .860 (.026) | .888 (.010) | .899 (.008) | .926 (.009) | .958 (.002) |
| *gain over scratch* | +.113 | +.101 | +.103 | +.102 | +.080 | +.093 |
| *seeds favouring ours* | 5/5 | 5/5 | 5/5 | 5/5 | 5/5 | 5/5 |
| Ours (scale-only) | 0.761 (Table 15) | | | | | |

**Table 19. Architecture ablation.** Entries are the $R^2$ advantage of our architecture over each ablated variant, averaged over $8$ seeds; parentheses give the number of seeds favouring ours. Paired $t$-test: $^{*}p < 0.05$, $^{**}p < 0.01$.

| Ablation | $b$=4 | 8 | 16 | 32 | 64 |
|---|---|---|---|---|---|
| No encoder (R1 removed) | .017 (5) | −.001 (3) | $.075^{*}$ (8) | .032 (5) | .004 |
| Shared output scale (R3 removed) | .019 (8) | $.005^{*}$ (8) | .018 (5) | .019 (6) | .001 |
| Unfactorised MLP | .029 (7) | $.059^{*}$ (7) | $.084^{**}$ (8) | $.099^{**}$ (8) | .008 |
| Swap: share encoder, relearn law (R2 removed) | $.064^{*}$ (6) | $.053^{*}$ (6) | $.121^{**}$ (8) | $.075^{*}$ (6) | $.051^{*}$ |

**Table 20. Every method fails on folded $|\alpha|$.** Scale-only calibration, mean $\pm$ s.d. over $5$ seeds. The signed column repeats Table 15.

| Method | signed $\alpha$ | folded $\lvert\alpha\rvert$ |
|---|---|---|
| MK-MMD | $0.448 \pm 0.031$ | $-0.894 \pm 0.268$ |
| DANN | $0.517 \pm 0.114$ | $-0.929 \pm 0.214$ |
| CORAL | $0.624 \pm 0.046$ | $-1.838 \pm 0.335$ |
| DARE-GRAM | $0.719 \pm 0.027$ | $-1.000 \pm 0.180$ |
| Imp. weighting | $0.753 \pm 0.015$ | $-1.913 \pm 0.947$ |
| RSD | $0.768 \pm 0.009$ | $-1.235 \pm 0.105$ |
| Ours | $0.761 \pm 0.017$ | $-2.473 \pm 1.068$ |

## *Per-seed few-shot results*

*[Per-seed few-shot table: regenerate this appendix with the command above.]*

**Table 21. Reduced-frequency mismatch, controlled.** Four groups within a $\pm 25\%$ band of $U$, each pre-trained independently, 15 seeds. All groups use the same number of training windows. $k$ and $\mathrm{Re}$ are referenced to wing-tip speed and $k_{\mathcal{T}} = 0.18$ (Appendix ). $\mathrm{Re}$ spans $1.15\times$ and is not ordered with $k$.

| $k$ | $f$ (Hz) | $\mathrm{Re}$ | $\lvert\log(k/k_{\mathcal{T}})\rvert$ | $b{=}16$ | $b{=}128$ |
| --- | --- | --- | --- | --- | --- |
| 0.27 | 6.5 | $5.6 \times 10^3$ | 0.44 | $0.610 \pm 0.054$ | $0.8934 \pm 0.0060$ |
| 0.33 | 8.1 | $6.2 \times 10^3$ | 0.62 | $0.620 \pm 0.045$ | $0.8936 \pm 0.0065$ |
| 0.42 | 10.4 | $6.0 \times 10^3$ | 0.86 | $0.667 \pm 0.092$ | $0.8965 \pm 0.0034$ |
| 0.50 | 13.1 | $6.5 \times 10^3$ | 1.04 | $0.652 \pm 0.028$ | $0.8948 \pm 0.0043$ |
| Pearson $r$ against $\lvert\log(k/k_{\mathcal{T}})\rvert$ | | | | $+0.86$ ($p = 0.14$) | $+0.69$ ($p = 0.31$) |

**Table 22. Narrowing the source’s pitch schedules.** Scale-only calibration on the robotic wing after pre-training on 60 source episodes whose conditioning vectors cluster tightly (*narrow*; per-channel standard deviation 0.52–0.63 of the full set) or on 60 drawn at random. Alignment weights are those selected for the full source. Mean $R^2 \pm$ s.d. over 5 seeds; $p$ from a paired $t$-test, pairing runs with the same seed and the same target split. Without alignment and for the non-metric penalties the narrowing makes no significant difference; the three metric penalties do significantly better on the narrow subset. The full-source column uses all 413 episodes, so its advantage reflects episode count, not diversity.

| Method | narrow ($n{=}60$) | random ($n{=}60$) | $p$ | full source |
| --- | --- | --- | --- | --- |
| Ours (no alignment) | $0.697 \pm 0.032$ | $0.695 \pm 0.030$ | 0.72 | 0.761 |
| Imp. weighting | $0.673 \pm 0.018$ | $0.663 \pm 0.023$ | 0.21 | 0.753 |
| MK-MMD | $0.534 \pm 0.019$ | $0.418 \pm 0.029$ | $< 0.001$ | 0.448 |
| Sinkhorn | $0.535 \pm 0.018$ | $0.354 \pm 0.050$ | 0.001 | — |
| Energy | $0.561 \pm 0.003$ | $0.425 \pm 0.022$ | $< 0.001$ | — |
| CORAL | $0.598 \pm 0.065$ | $0.669 \pm 0.036$ | 0.06 | 0.624 |
| DARE-GRAM | $0.712 \pm 0.021$ | $0.726 \pm 0.025$ | 0.06 | 0.719 |
| DANN | $0.610 \pm 0.049$ | $0.620 \pm 0.083$ | 0.74 | 0.517 |
| RSD | $0.699 \pm 0.027$ | $0.705 \pm 0.018$ | 0.57 | 0.768 |

## *Per-seed architecture ablation*

## *Per-seed scale-only calibration*

*[Per-seed scale-only table: regenerate this appendix with the command above.]*

**Table 23.** Per-seed $R^2$ for the architecture ablation of Table 19, eight seeds. Adaptation is full fine-tuning throughout; only the architecture differs.

| Method | seed | $b$=4 | $b$=8 | $b$=16 | $b$=32 | $b$=64 | $b$=128 |
|---|---|---|---|---|---|---|---|
| Ours | 0 | .782 | .812 | .875 | .879 | .897 | .917 |
| | 1 | .809 | .867 | .855 | .740 | .909 | .924 |
| | 2 | .704 | .817 | .866 | .862 | .894 | .912 |
| | 3 | .845 | .859 | .862 | .869 | .899 | .920 |
| | 4 | .630 | .713 | .850 | .690 | .897 | .918 |
| | 5 | .830 | .760 | .874 | .879 | .895 | .910 |
| | 6 | .691 | .670 | .854 | .880 | .895 | .909 |
| | 7 | .729 | .735 | .849 | .873 | .885 | .908 |
| | *mean* | **.752** | **.779** | **.861** | **.834** | **.896** | **.915** |
| | *s.d.* | .076 | .071 | .010 | .075 | .007 | .006 |
| No encoder | 0 | .743 | .818 | .839 | .746 | .896 | .917 |
| | 1 | .744 | .841 | .847 | .858 | .903 | .914 |
| | 2 | .752 | .775 | .766 | .770 | .894 | .913 |
| | 3 | .776 | .724 | .829 | .848 | .884 | .912 |
| | 4 | .560 | .726 | .685 | .707 | .888 | .904 |
| | 5 | .844 | .768 | .873 | .884 | .903 | .911 |
| | 6 | .812 | .797 | .759 | .761 | .897 | .917 |
| | 7 | .656 | .794 | .684 | .840 | .873 | .898 |
| | *mean* | **.736** | **.780** | **.785** | **.802** | **.892** | **.911** |
| | *s.d.* | .090 | .041 | .073 | .064 | .010 | .007 |
| Shared scale | 0 | .717 | .812 | .875 | .878 | .897 | .916 |
| | 1 | .803 | .862 | .854 | .730 | .899 | .924 |
| | 2 | .693 | .815 | .862 | .861 | .895 | .912 |
| | 3 | .792 | .859 | .863 | .869 | .900 | .921 |
| | 4 | .626 | .709 | .848 | .685 | .897 | .917 |
| | 5 | .828 | .746 | .876 | .881 | .895 | .908 |
| | 6 | .691 | .656 | .715 | .743 | .894 | .908 |
| | 7 | .723 | .734 | .848 | .874 | .886 | .908 |
| | *mean* | **.734** | **.774** | **.843** | **.815** | **.895** | **.914** |
| | *s.d.* | .068 | .074 | .053 | .081 | .004 | .006 |
| Unfactorised MLP | 0 | .771 | .763 | .754 | .787 | .881 | .915 |
| | 1 | .789 | .652 | .822 | .647 | .879 | .902 |
| | 2 | .737 | .763 | .768 | .760 | .898 | .921 |
| | 3 | .804 | .815 | .852 | .868 | .898 | .924 |
| | 4 | .606 | .698 | .814 | .681 | .892 | .917 |
| | 5 | .720 | .772 | .778 | .761 | .899 | .916 |
| | 6 | .685 | .641 | .734 | .745 | .892 | .913 |
| | 7 | .676 | .655 | .692 | .634 | .872 | .906 |
| | *mean* | **.724** | **.720** | **.777** | **.735** | **.889** | **.914** |
| | *s.d.* | .066 | .067 | .052 | .078 | .010 | .007 |
| Swap (share encoder) | 0 | .659 | .694 | .730 | .780 | .846 | .874 |
| | 1 | .700 | .774 | .730 | .756 | .851 | .872 |
| | 2 | .644 | .732 | .760 | .738 | .838 | .871 |
| | 3 | .733 | .751 | .725 | .778 | .843 | .868 |
| | 4 | .711 | .746 | .742 | .735 | .845 | .873 |
| | 5 | .716 | .691 | .755 | .765 | .850 | .870 |
| | 6 | .693 | .702 | .733 | .759 | .852 | .865 |
| | 7 | .653 | .719 | .743 | .762 | .842 | .879 |
| | *mean* | **.689** | **.726** | **.740** | **.759** | **.846** | **.871** |
| | *s.d.* | .033 | .030 | .013 | .016 | .005 | .004 |